\documentclass[10pt,twocolumn,letterpaper]{article}

 \usepackage[pagenumbers]{cvpr} 

\usepackage{colortbl}
\usepackage{tabularx}
\usepackage{multirow}
\usepackage{pifont}
\usepackage{amssymb} 

\usepackage{amsmath} 
\usepackage{bm}
\usepackage{epigraph}
\definecolor{cvprblue}{rgb}{0.21,0.49,0.74}
\usepackage[pagebackref,breaklinks,colorlinks,allcolors=cvprblue]{hyperref}

\def\confName{CVPR}
\def\confYear{2027}

\title{WhereMoves: Informative and Efficient Point Trajectory \\ WAMs by Anticipating \textit{Where} Motion Will Occur}

\author{
Om Khangaonkar$^{1}$,
Ahmadreza Moradipari$^{2}$,
Kyungtae Han$^{2}$,\\
Shatadal Mishra$^{2}$,
Soheil Kolouri$^{3}$,
Hamed Pirsiavash$^{1}$\\[0.5em]
$^{1}$University of California, Davis
$^{2}$Toyota Motor NA, InfoTech Labs
$^{3}$Vanderbilt University \\ [0.5em]
\href{https://reachomk.github.io/wheremoves}
{\texttt{reachomk.github.io/wheremoves}}
}
\makeatletter
\let\cvpr@maketitle\@maketitle
\def\@maketitle{%
  \cvpr@maketitle
  
  \vspace{-0.5cm}
  \noindent\includegraphics[width=\textwidth]{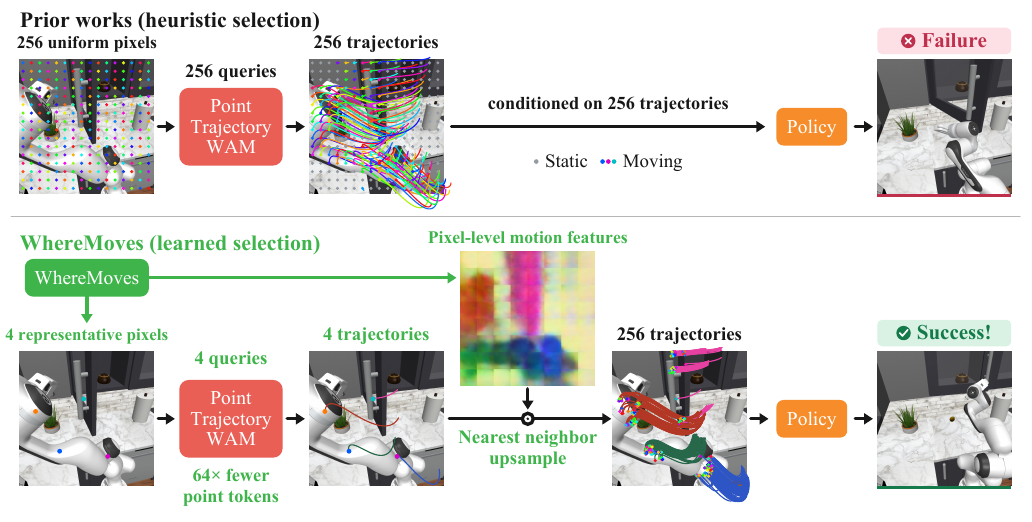}%
  \par
  \vspace{-10pt}
  \captionof{figure}{\textbf{Learning \textit{where} to predict motion enables more informative and efficient point trajectory world models.} Given an image, our model predicts $K$ representative pixels and pixel-level motion features that group pixels by their expected future motion. By selecting points that capture distinct, task-relevant motions, our method provides more \textit{informative} trajectories than baselines, which select many static or uninformative points. We further improve \textit{efficiency} by generating only $K$ trajectories and upsampling by reusing this displacement within each motion group, vastly reducing the number of generated trajectories while supplying the policy’s required inputs.}%
  \par\vspace{8pt}%
}
\makeatother
\begin{document}
\maketitle
\begin{abstract}
World-action models (WAMs) are only useful for robots if they anticipate informative changes in the scene. Point trajectory WAMs offer an alternative to video generation by forecasting motion without predicting appearance. However, we observe that their heuristic pixel selection wastes compute when generating static or redundant trajectories and conditions policies on irrelevant motion. We introduce WhereMoves to learn where future motion will occur before predicting how it will unfold. We formulate this as jointly localizing pixels representing distinct and informative    future motions and grouping pixels with redundant future motion. We combine these subtasks by generating trajectories for the small set of localized pixels and then propagating those trajectories to other pixels within each motion group. This decouples the number of generated trajectories from the number supplied to the policy, speeding up the WAM in addition to improving rollouts. Simply selecting and grouping pixels with WhereMoves improves task success rate over heuristic baselines, while reducing WAM FLOPs by over $6\times$ from generating $64\times$ less trajectories. Our findings suggest learning where future motion occurs can enable more informative and efficient point trajectory WAMs.

\end{abstract}
  \vspace{-0.5cm}




\section{Introduction}
\label{sec:introduction}

\setlength{\epigraphwidth}{0.85\linewidth}
\epigraph{%
   [On concentration] \textit{It implies withdrawal from some things
  in order to deal effectively with others.} %
}{William James, \textit{The Principles of Psychology}
\cite{james1890principles}}
\vspace{-0.25cm}

\begin{figure*}[t]
    \centering
    \setlength{\tabcolsep}{1pt}
    \begin{tabular}{@{}ccccc@{}}
        \textbf{Random} &
        \textbf{Grid} &
        \textbf{DINOv2} &
        \textbf{DINOv3} &
        \textbf{WhereMoves (ours)} \\[3pt]

        \includegraphics[width=0.2\textwidth]{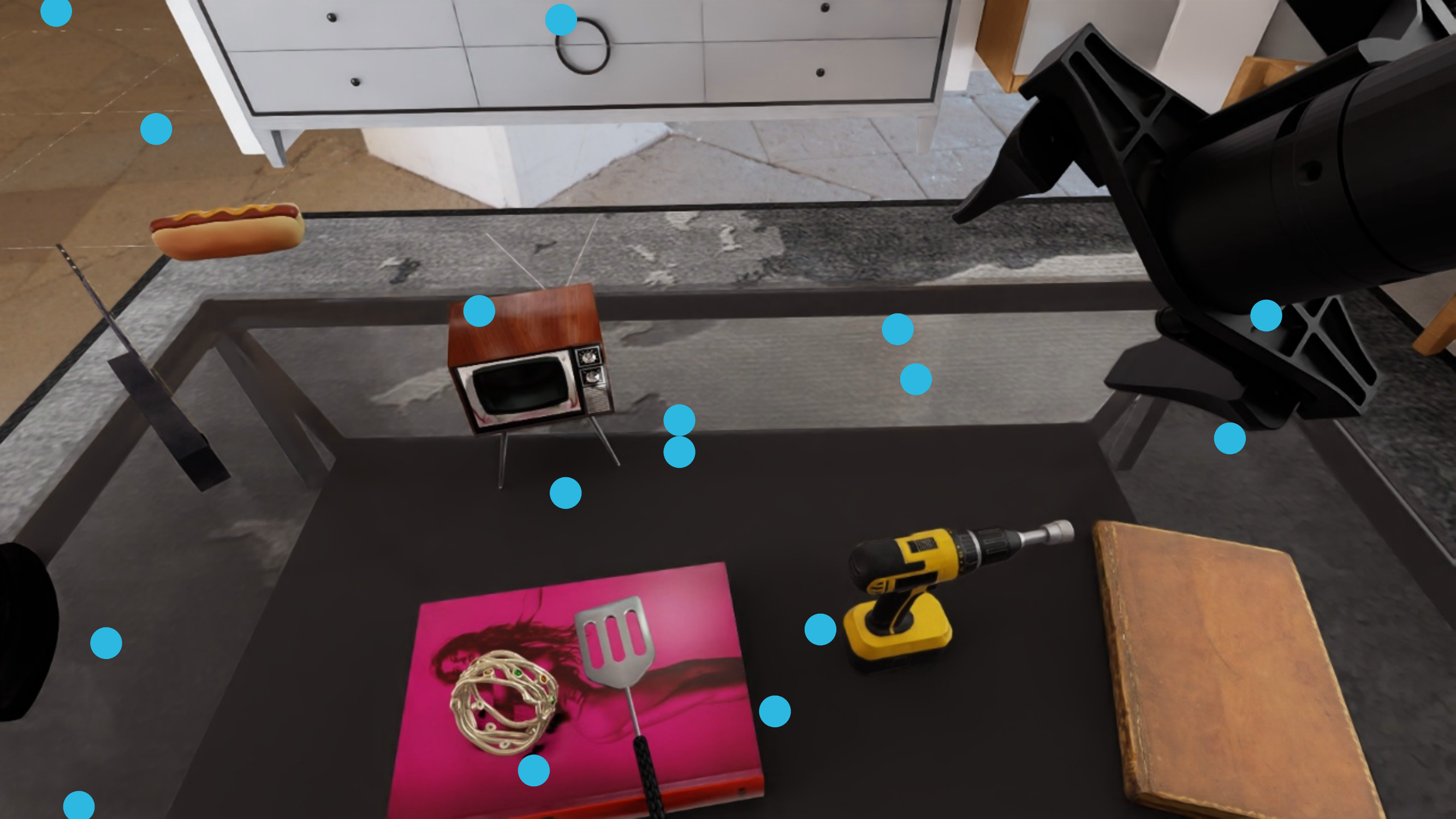} &
        \includegraphics[width=0.2\textwidth]{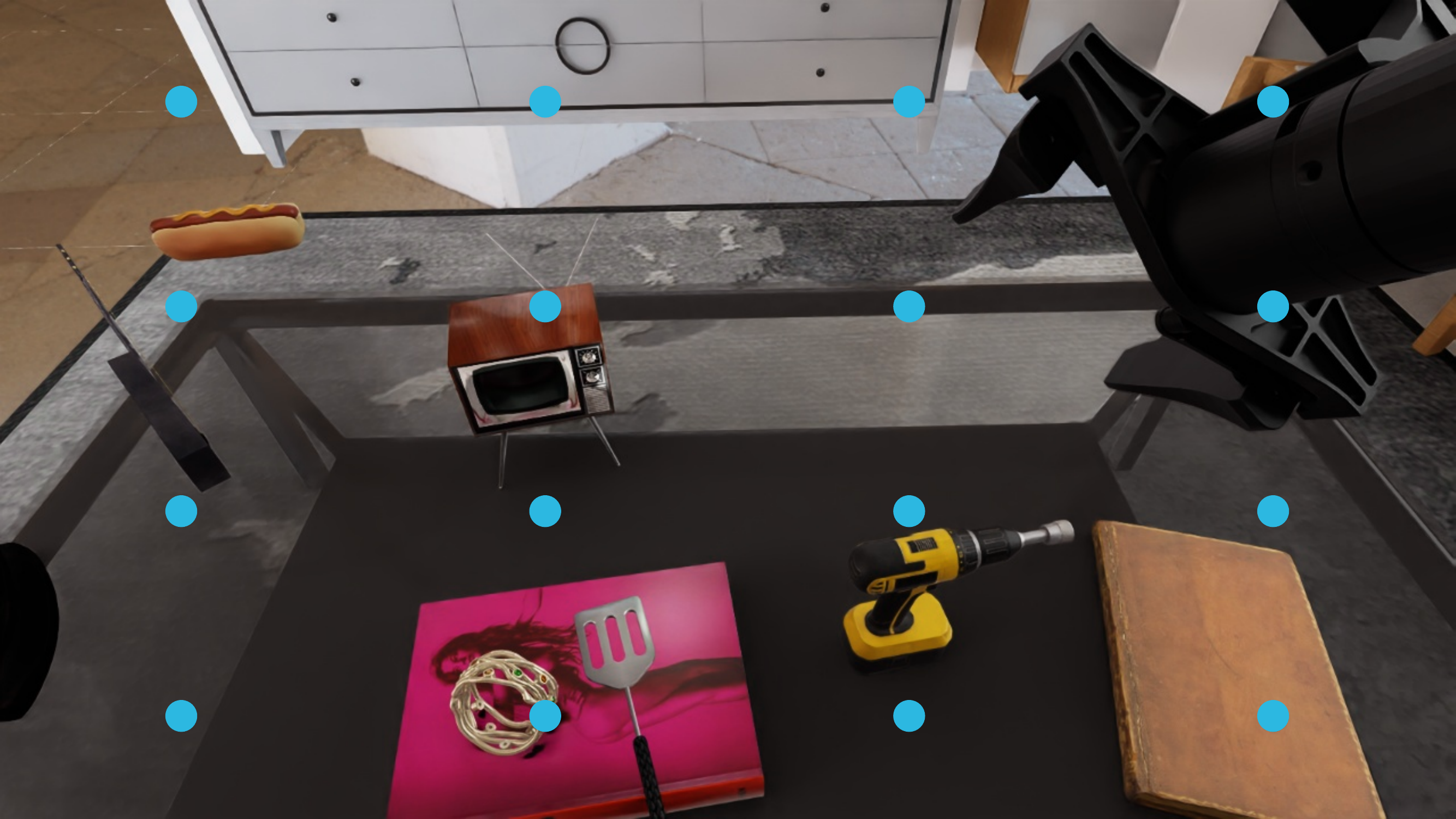} &
        \includegraphics[width=0.2\textwidth]{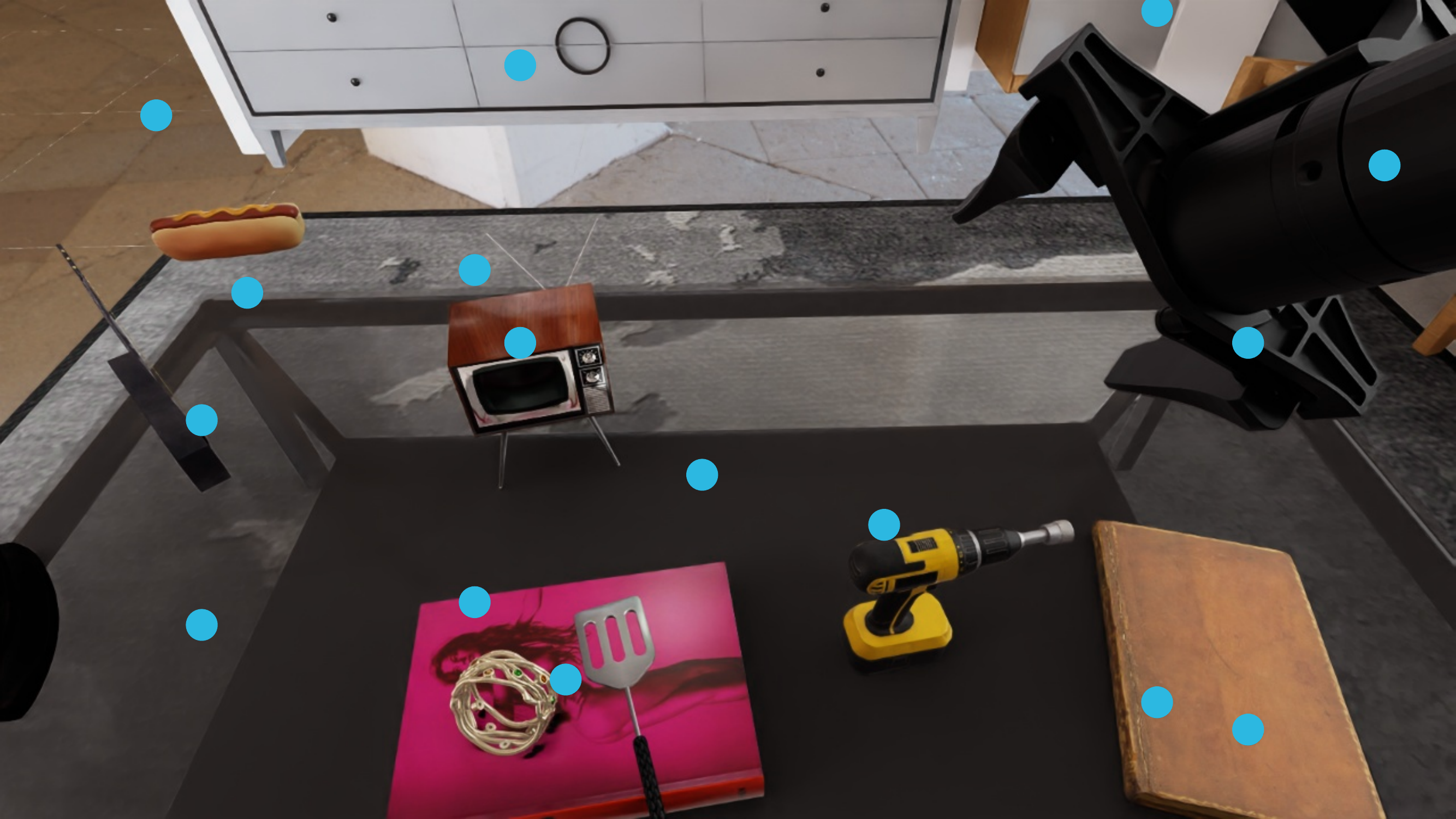} &
        \includegraphics[width=0.2\textwidth]{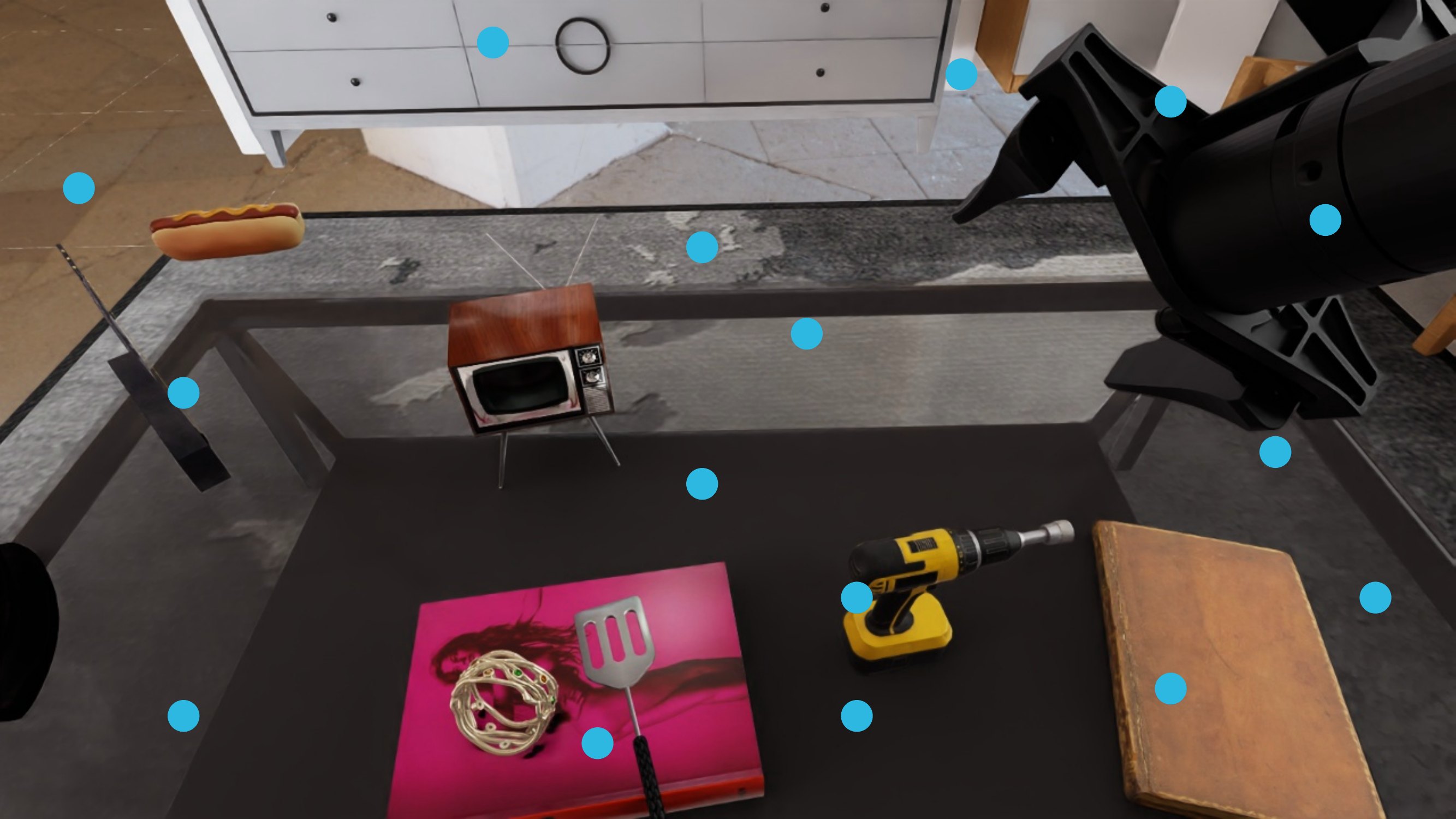} &
        \includegraphics[width=0.2\textwidth]{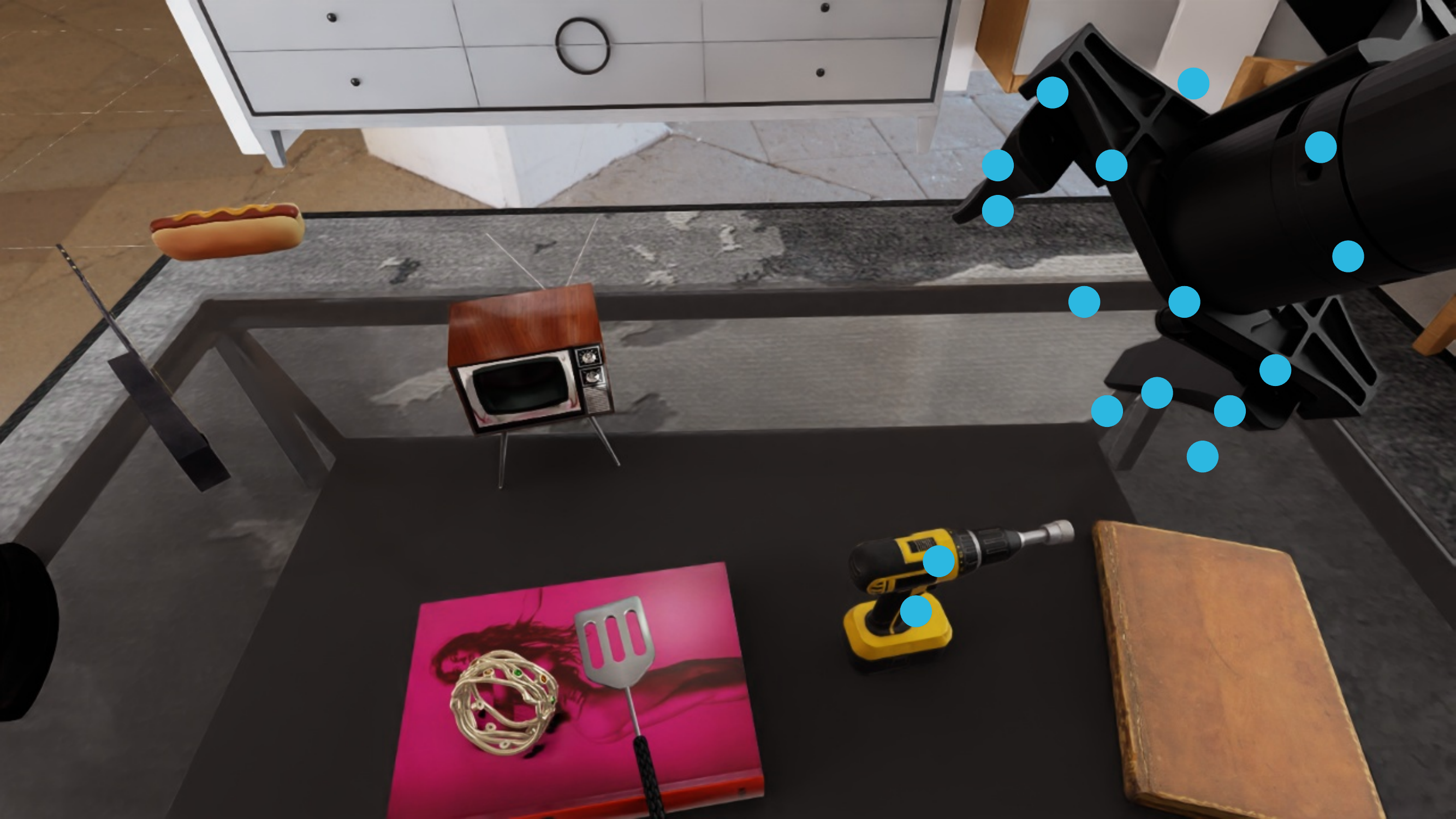} \\

        \includegraphics[width=0.2\textwidth]{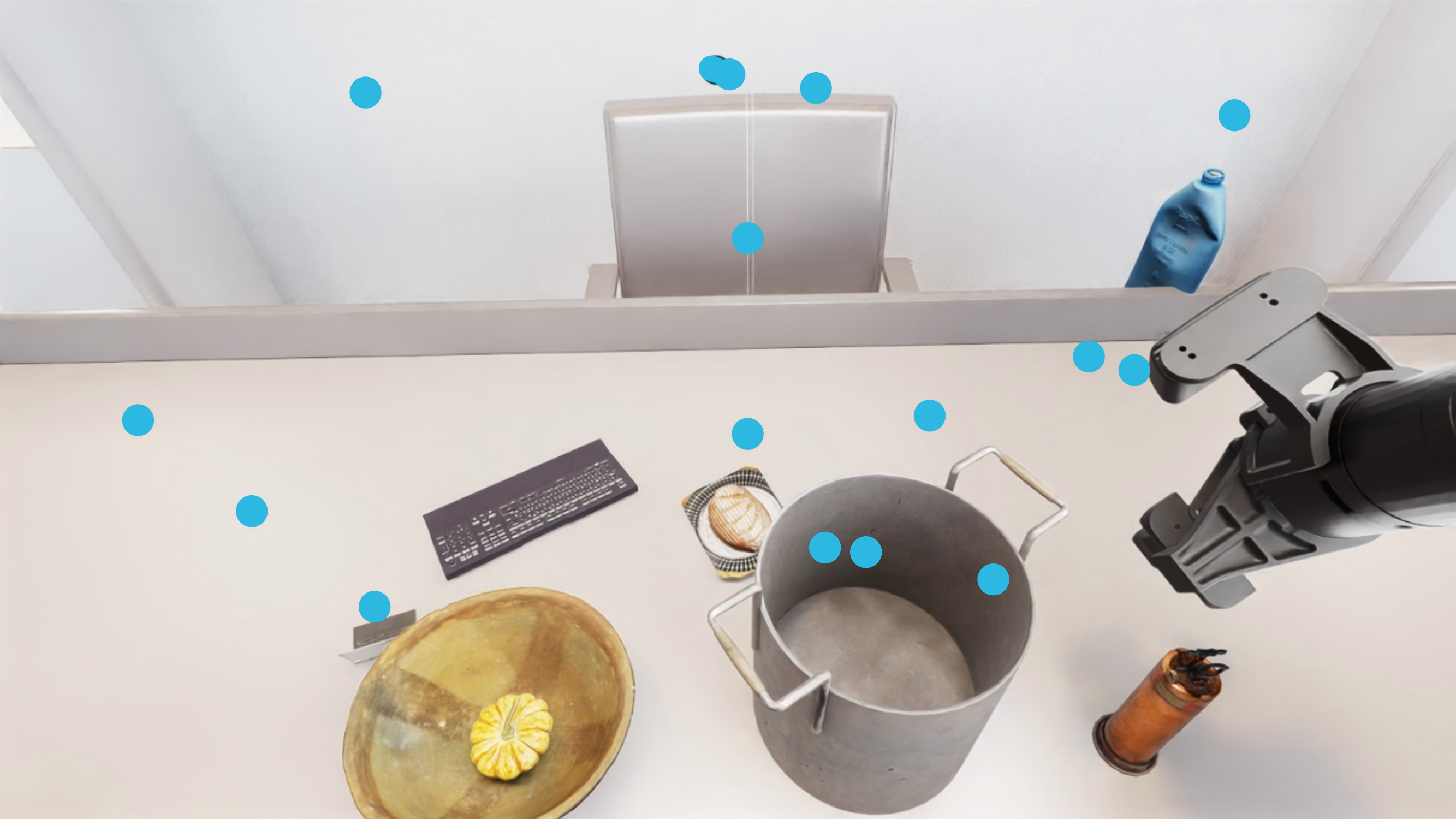} &
        \includegraphics[width=0.2\textwidth]{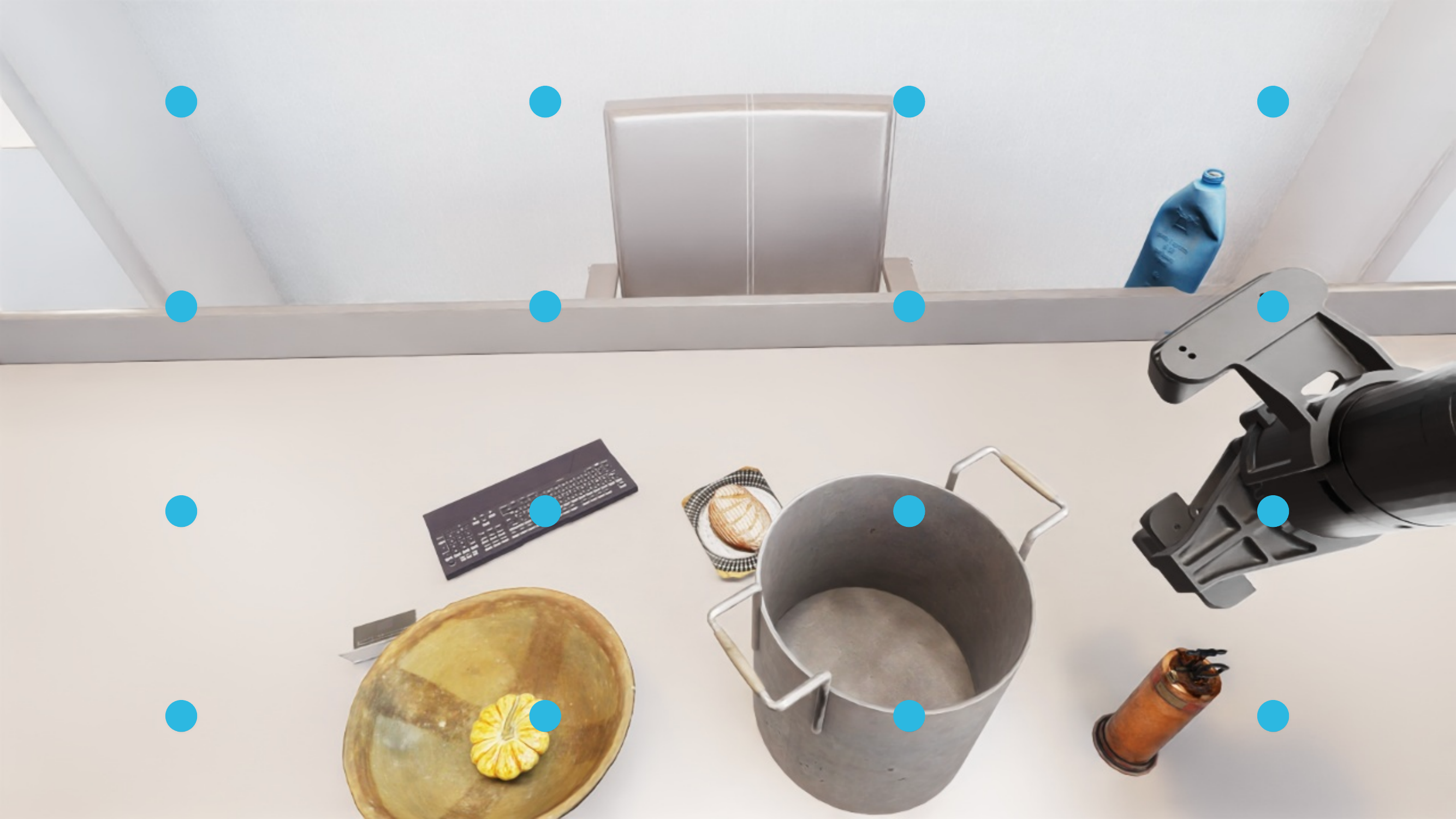} &
        \includegraphics[width=0.2\textwidth]{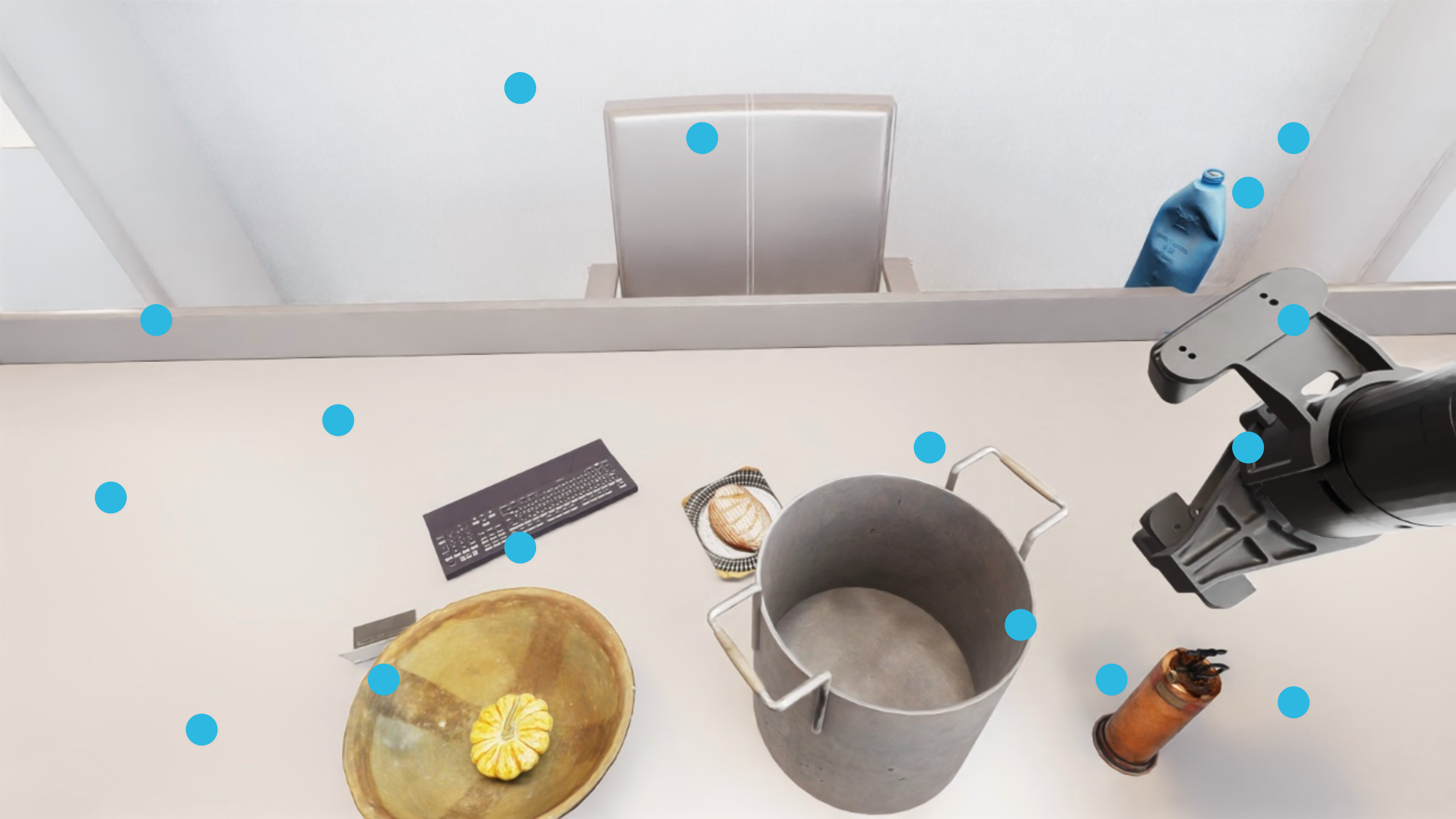} &
        \includegraphics[width=0.2\textwidth]{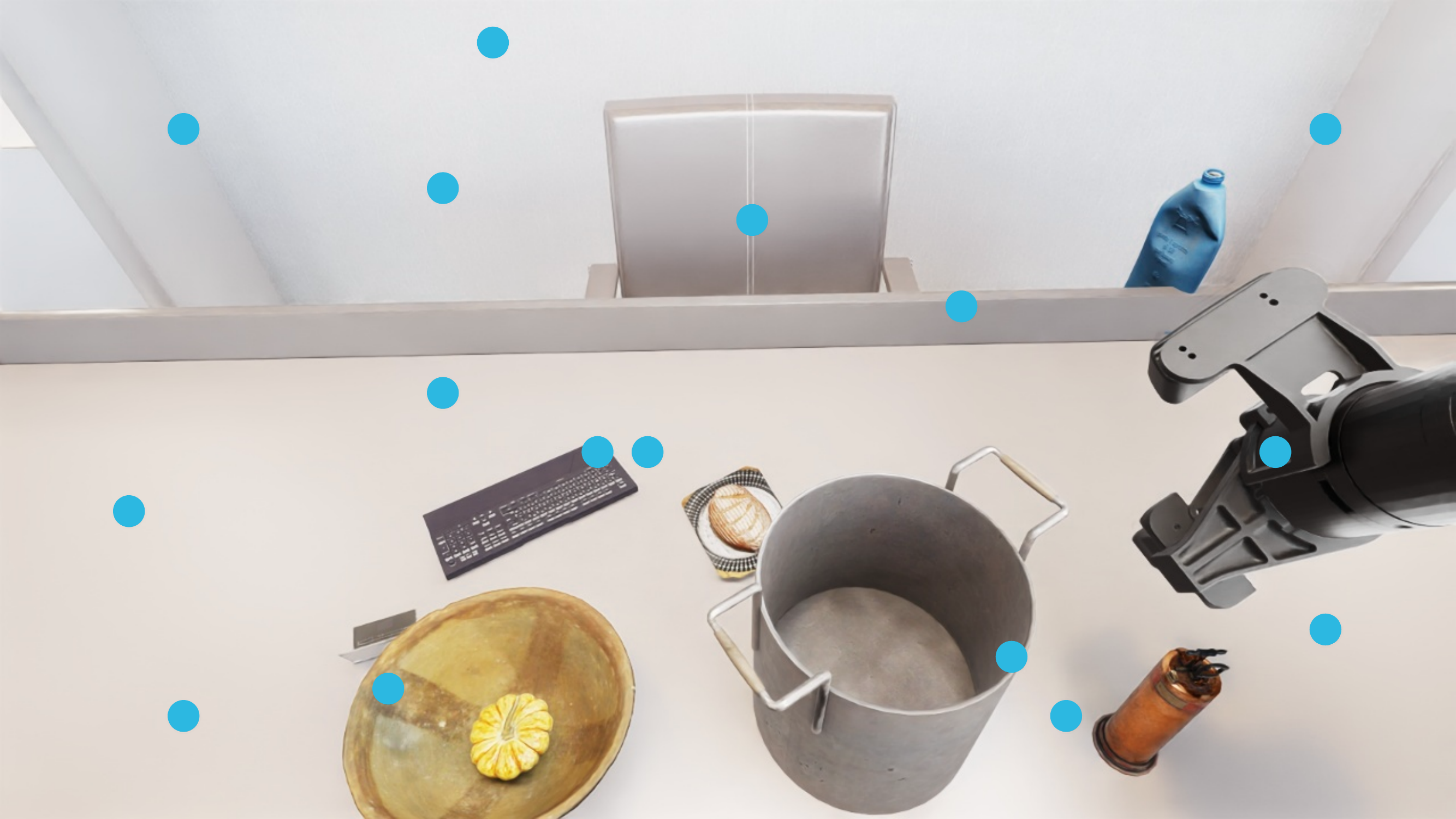} &
        \includegraphics[width=0.2\textwidth]{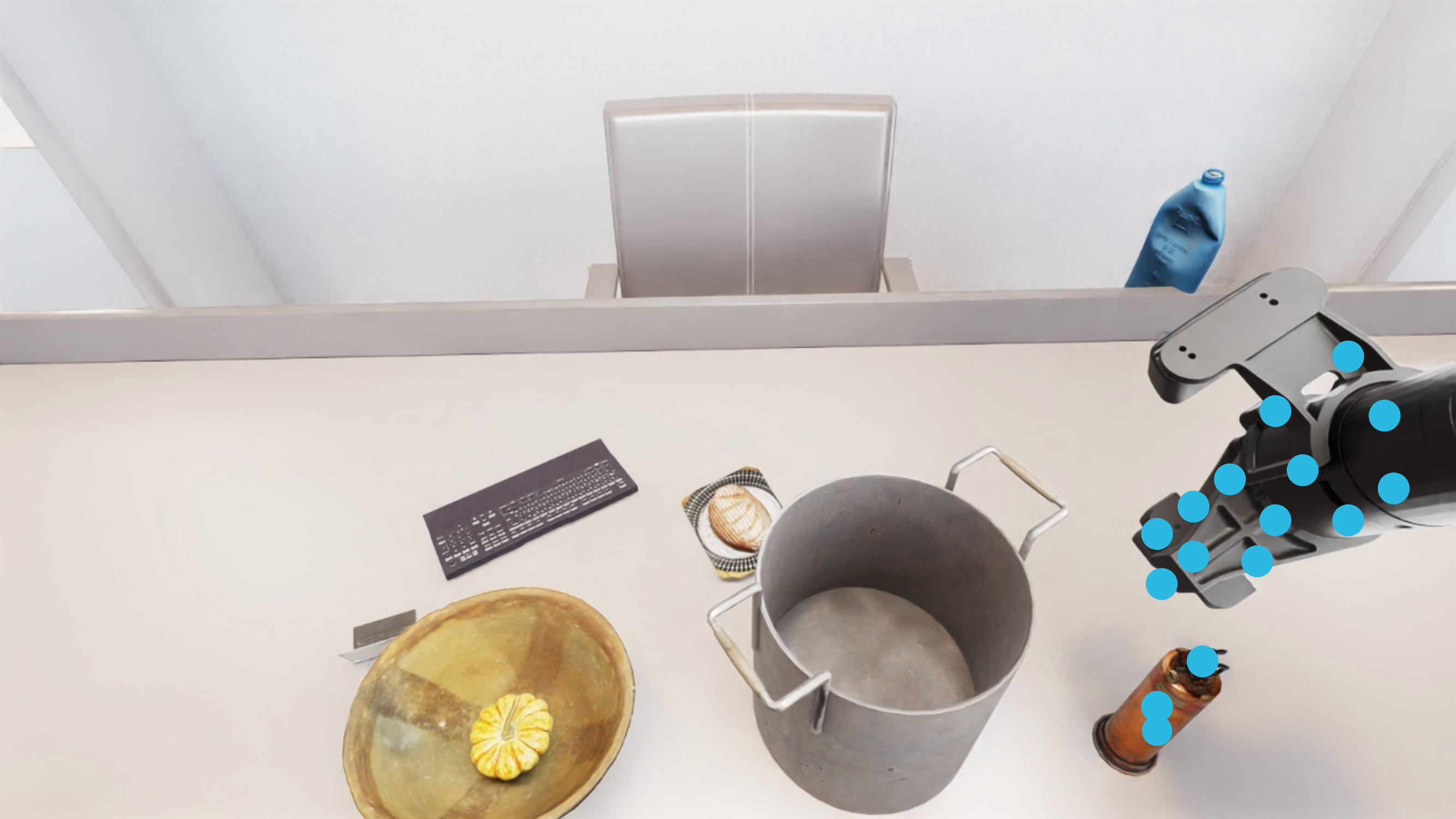}

    \end{tabular}
    \caption{\textbf{We argue point trajectory WAMs should \textit{learn} which points to select, rather than using fixed heuristics. } This enables us to infer which object the robot will reach for based on the scene's context alone. For example, our model places points on only the drill and the robot arm based on the robot's pose. In contrast, heuristic selection tends to miss moving objects and anticipates (mostly static) motion for irrelevant objects.  }
    \label{fig:synthverse_baselines}
  \vspace{-0.5cm}

\end{figure*}
%
Most of the scene is a distraction.  Consider unlocking a door. Even though the key and the door have different appearances and locations, they share almost identical motion when opening. Conversely, putting the key into the lock  requires focusing on a miniscule amount of the scene's pixels yet is required to successfully unlock the door. Humans intuitively infer from the scene's context where distinct and relevant motion is likely to arise, and focus on reasoning about how that region will change. 

Visual world models provide robots with a similar ability to reason about the future. Given an observation of the present and an action condition, these models attempt to predict how the scene will change \cite{ha2018world,bar2025navigation}. Such predictions have proven valuable for robotic control by allowing agents to reason about the effects of their actions before executing them \cite{pmlr-v305-bharadhwaj25a, black2024zero}. Forecasting future motion as point trajectories \cite{boduljak2026happens} is emerging as a promising alternative to video prediction, as it provides correspondences for free and does not require generating appearance.


But just like when opening a door, the usefulness of these anticipated trajectories depends not only on how accurately the points move, but also on which points we choose to anticipate motion for. Existing approaches typically select points heuristically (i.e. grid selection \cite{boduljak2026happens}, feature clustering \cite{lee2026mu_0}), which disregards \textit{where} the scene is likely to move or what parts have similar motion. As a result, they predict motion for redundant or static pixels, hurting the performance of the downstream policy and increasing point trajectory generation compute linearly (at best) with the number of points.

Our core insight is that we should predict which pixels will move together, and which set of points will best represent that motion \textit{before} generating the future motion itself. We hypothesize this will result in generated trajectories with more distinct motion, improving \textit{informativeness} to downstream applications, and also improve the \textit{efficiency} of the point trajectory WAM by reducing compute wasted on redundant or unhelpful trajectories. 

We therefore learn a model that jointly predicts representative pixels and per-pixel motion groupings, where each group contains pixels with motion redundant to their representative. Assuming we want to anticipate futures for $K$ pixels, we predict $K+1$ motion groups, where the additional motion group represents "background" pixels with static or irrelevant motion. We then forecast motion for \textit{only} the $K$ representative pixels. To upsample the representative motions to every pixel, we simply assign each pixel their corresponding representative pixel's displacement trajectory. This can be viewed as \textit{encoding} scene motion into a compact set of representative pixels, then \textit{decoding} back to a close reconstruction of the scene’s original dense motion by propagating each representative's predicted trajectory across its motion group.

To train our model, we leverage future motion as supervision for selecting and grouping pixels in the present. First, we filter out static or uninformative trajectories (corresponding to our additional motion group). Then, for a given $K$, we cluster the remaining trajectories into $K$ groups by their displacement over time. Each cluster provides us with a representative pixel (its center's pixel location) and the motion group (the pixel locations of other trajectories in the cluster, and which representative pixel they correspond to). Then, we simply train a model to predict the set of $K$ representative pixels and the corresponding representative pixel for each pixel. 

Empirically, our selected points better represent future motion, reducing trajectory reconstruction error across several in-distribution and out-of-distribution datasets. In addition, when used to guide trajectory-conditioned robot policies, our selection substantially improves the task success relative to heuristic selection. This suggests that our learned selection makes the predicted trajectory set more \textit{informative} for robot control by conditioning the policy on diverse motions that better enable task success.


Additionally, our learned selection and motion-group upsampling improve \textit{efficiency}. Because the predicted motion groups enable us to map predicted trajectories to pixels with similar future motion, we can \textit{decouple} the number of trajectories we need to generate from the number of trajectories the policy is conditioned on. For example, we can generate \textit{just four distinct trajectories}, expand them to 256 policy inputs using a nearest-neighbor upsample, and perform nearly the same as directly generating 256 trajectories. However, generating four trajectories consumes over 6$\times$ less FLOPs and 2.5$\times$ less latency at inference time compared to generating 256. 

The effectiveness of our method reveals a relatively unexplored direction in world modeling:  predicting distinctness and redundancy in a scene's motion \textit{prior to} modeling the motion itself. This is in contrast with prior works which do not consider the former \cite{boduljak2026happens, lee2026mu_0, bharadhwaj2024track2act, hung20263pointr, duisterhof2026pointzero, hung2026modality, xu2025flow}. Given the effectiveness, speed, and flexibility of our method, we hope that future world models will benefit from learning \textit{where} distinct future motion will occur. 

\section{Related Work}
\label{sec:related-work}
\textbf{Anticipating future motion. } Anticipating future motion and its impacts, commonly referred to as \textit{world modelling}, has recently become widely used to enable robots to reason about the future prior to taking an action. Most works anticipate the future using video \cite{vondrick2016generating,pmlr-v305-bharadhwaj25a, liang2024dreamitate}, a visual representation \cite{vondrick2016anticipating, zhou2024dino}, or using point trajectories \cite{boduljak2026happens, lee2026mu_0, bharadhwaj2024track2act, bharadhwaj2026motionforesight, zhang2026molmomotion, thakkar2026forecasting, hung20263pointr, duisterhof2026pointzero, hung2026modality, xu2025flow, huang2026pointworld,wen2023any}. Many recent works, including our work, have focused on point trajectories because they represent motion while being invariant to appearance or embodiment. However, most works do not place much emphasis on \textit{which} points to anticipate futures for. It is common to select points using random selection \cite{hung20263pointr}, a grid layout \cite{hung2026modality, boduljak2026happens}, by clustering self-supervised features \cite{lee2026mu_0}, or by generating many trajectories and filtering to a smaller amount \cite{xu2025flow}. All of these are \textit{heuristic}, while ours is learned from future motion itself. In addition, in Section \ref{sec:experiments} we show our learned selector is substantially better than baselines.

\textbf{Keypoint selection. }
The vision community has long been interested in identifying useful points to focus on. This has ranged from early handcrafted task-specific points for tracking and matching \cite{harris1988combined, shi1994good, lowe2004distinctive}, to more recent learned models that jointly identify keypoints and correspondences \cite{detone2018superpoint, revaud2019r2d2}. Additionally, the community has focused on semantic keypoints (which identify meaningful object parts), by clustering self-supervised features \cite{amir2021deep} or training detectors to localize predefined landmarks \cite{yang2024x}. Finally, some works also learn keypoints of motion \cite{minderer2019unsupervised} or for robot control \cite{vecerik2024robotap}. However, we utilize our keypoints to improve the informativeness and efficiency of point trajectory WAMs. 

\textbf{Motion and segmentation. } Many prior works have also focused on the close relationship between a scene's motion and its perceptual grouping. Many works have shown it is possible to use point trajectories as weak supervision for segmentation, often by grouping together pixels with similar motion, like us \cite{karazija24learning, choudhury+karazija22gwm, karazija2022unsupervised, brox2010object}. The opposite is also common, with some works learning point trajectories supervised by segments \cite{som2024, sevilla2016optical, park2024trackime}.  However, unlike us, these works are interested in the grouping itself, while we utilize it to improve the efficiency of point trajectory WAMs.

\textbf{Token selection and merging. } Our approach is conceptually inspired by token reduction for efficient ViTs \cite{rao2021dynamicvit, fayyaz2022adaptive, yin2022vit, bolya2022token, liang2022not}. These works similarly observed a relationship between the large amount of redundancy in natural images, and a small number of patches that provide informative signal to solve vision tasks. Despite these similarities, we are not only focused on efficiency and also show \textit{improvement} when reducing the token count by learning to "upsample" to pixels with similar motion. 
\begin{figure*}[t]
  \centering
  \includegraphics[width=\textwidth]{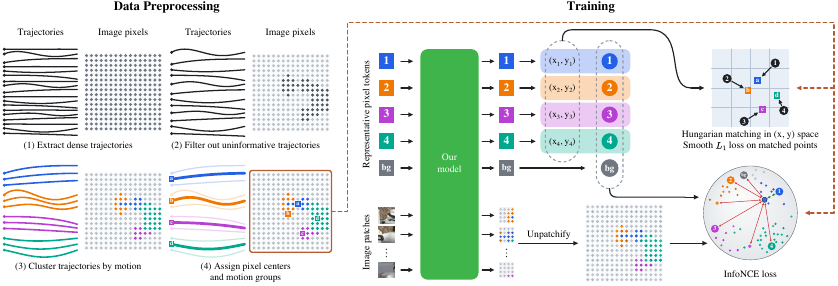}
  \caption{\textbf{Training data, model architecture, and losses. } We obtain image labels by clustering future point trajectories based on relative displacements. Our model jointly attends over the image patches and representative pixel tokens to produce an unordered set of representative pixel locations, and pixel-level motion features. We learn accurately predict the pixel location via bipartite matching and a regression loss. In addition, we learn to accurately predict motion features via a contrastive InfoNCE loss that pulls together embeddings from the same motion group while pulling apart from other groups. }
  \label{fig:method}
  \vspace{-0.5cm}

\end{figure*}

\section{Method}
\label{sec:method}
\label{subsec:data}
\begin{table}[t]
\centering
\small
\renewcommand{\arraystretch}{1.05}
\begin{tabular}{@{}>{\raggedright\arraybackslash}m{0.72in}@{\hspace{16pt}}
  >{\centering\arraybackslash}m{0.3in}@{\hspace{4pt}}
  >{\centering\arraybackslash}m{0.45in}@{\hspace{4pt}}
  >{\centering\arraybackslash}m{0.33in}@{\hspace{4pt}}
  >{\raggedright\arraybackslash}m{1.1in}@{}}
\toprule
\textbf{Dataset} &
\textbf{Dense} &
\shortstack{\textbf{Perfect}\\\textbf{Tracks}} &
\textbf{Size} &
\textbf{Content} \\
\midrule
\shortstack[l]{RoboCasa \cite{nasiriany2024robocasa}}
    & $\checkmark$
    & $\checkmark$
    & 5.3m
    & robot manipulation \\
    
\shortstack[l]{Syn4D \cite{jiang2026syn4d}}
    & $\checkmark$
    & $\checkmark$
    & 92k
    & human/animal motion \\

\shortstack[l]{SynthVerse \cite{zhao2026synthverse}}
    & \ding{55}
    & $\checkmark$
    & 61k
    & human/robot motion \\

\shortstack[l]{Im2Flow2Act \cite{xu2025flow}}
    & $\checkmark$
    & $\checkmark$
    & 60k
    & robot manipulation \\
\bottomrule
\end{tabular}
\caption{\textbf{A comparison of our training mix. } The size is the number of labeled images. The bulk of our training mix is a large-scale trajectory dataset extracted from Robocasa simulations. All datasets contain perfect tracks from simulation without noise from real-world estimation.}
\label{tab:dataset_stats}
\vspace{-0.5cm}
\end{table}
Given an RGB image $x \in \mathbb{R}^{H\times W\times 3}$ of a scene, our goal is to 1) select a small subset of $K$ pixels whose future trajectories best represent the distinct and relevant motions in the scene and 2) predict, for every remaining pixel, which of the $K$ selected pixels has the most similar future motion. Let $\mathcal{P}=\{p_1,\ldots,p_k\}$, where each $p_k\in\mathbb{R}^2$ denotes one of the $K$ representative pixel locations. Our model $f$ takes the first frame and $K$ as input and jointly predicts $\mathcal P$ and a per-pixel assignment to one of $\{0\ldots K\}$, where $0$ represents background. Note that our training uses future tracks for supervision, while inference uses \textit{only} the current image. 

However, there are two key challenges we must overcome to create $f$. First, we need large-scale supervision that identifies which points are most informative about future motion. Existing trajectory datasets primarily provide labels for \emph{how} points move, but do not indicate \emph{which} points should be selected to compactly represent the distinct, task-relevant motions in a scene. Second, $f$ should support a variable number of $K$ representative pixels and $K+1$ possible assignments for each pixel. 
\subsection{Data}

We use 4 datasets of point trajectories to train our model, detailed in Table \ref{tab:dataset_stats}. Many of the currently available datasets have either 1) a very small number of samples or 2) noisy or sparse labels generated by learned trackers \cite{karaev2024cotracker}. Thus, we introduce a point trajectory dataset derived from Robocasa \cite{nasiriany2024robocasa}, a large-scale simulation framework for everyday robotic manipulation in diverse kitchen environments. We execute robot actions in the RoboCasa simulation and extract point trajectories directly from mesh locations at every timestep. This avoids the computational cost of running dense tracking over rendered videos while providing exact simulator ground-truth 3D locations and correspondences. Moreover, the scale of the RoboCasa MimicGen demonstrations allows us to construct a dataset approximately several times larger than those used in prior work \cite{boduljak2026happens, xu2025flow, huang2026pointworld}. We hope it will be useful to the community. We also mix in the three additional datasets listed in Table \ref{tab:dataset_stats}.

{\noindent \bf Filtering:} Next, we determine which tracked pixels are relevant to the task (visualized in Fig. \ref{fig:method}). For simplicity, we filter out trajectories corresponding to approximately static points. For RoboCasa \cite{nasiriany2024robocasa}, Syn4D \cite{jiang2026syn4d}, and SynthVerse \cite{zhao2026synthverse}, we use a heuristic motion filter, with the specific threshold chosen according to the statistics of each dataset (e.g., exclude pixels with $<1$ mm total motion over the trajectory). More broadly, this filter can also encode task-specific priors. For example, Im2Flow2Act \cite{xu2025flow} excludes tracks for several reasons, including tracks near the top of the image, tracks on irrelvant objects, and tracks with insufficient motion, based on what is useful for its downstream policy. At train time, the filter can therefore be chosen to reflect the motions relevant to a particular downstream task. Our model can thus learn to select representative pixels within the filter's constraints.

{\noindent \bf Clustering:} Finally, to determine the best points to select as groundtruth, we cluster the filtered trajectories based on their displacement over time.  
We cluster the trajectories using K-medoids, analogous to K-means but with each cluster center constrained to be a pixel's trajectory. We use Euclidean distance to cluster 3D displacements compared to the first frame. We use the $K$ medoids as the scene's representative pixels. We also save, for each pixel, its cluster assignment, if it was filtered out, or did not have a trajectory. Thus, for each image, we automatically annotate the set of representative pixels $\mathcal M=\{m_1,\ldots,m_K\}$ and map each pixel to one of $\{0..K\}$ where $0$ represents background.



  \begin{table*}[t]
    \centering
    \small
    \setlength{\tabcolsep}{0.75pt}
    \begin{tabularx}{\textwidth}{@{}lc*{12}{>{\centering\arraybackslash}X}@{}}
      \toprule
      & & \multicolumn{3}{c}{2D} & \multicolumn{9}{c}{3D} \\
      \cmidrule(lr){3-5}\cmidrule(lr){6-14}
      & & \multicolumn{3}{c}{Im2Flow2Act}
      & \multicolumn{3}{c}{RoboCasa}
      & \multicolumn{3}{c}{SynthVerse}
      & \multicolumn{3}{c}{Syn4D} \\
      \cmidrule(lr){3-5}\cmidrule(lr){6-8}\cmidrule(lr){9-11}\cmidrule(lr){12-14}
      Method & \shortstack{Oracle\\assignment} & ADE $\downarrow$ & FDE $\downarrow$ & PWT $\uparrow$
             & ADE $\downarrow$ & FDE $\downarrow$ & PWT $\uparrow$
             & ADE $\downarrow$ & FDE $\downarrow$ & PWT $\uparrow$
             & ADE $\downarrow$ & FDE $\downarrow$ & PWT $\uparrow$ \\
      \midrule
      \rowcolor[gray]{0.9} Oracle selection & $\checkmark$ & 0.56 & 1.35 & 94.97 & 3.10 & 5.77 & 97.96 & 58.24 & 79.63 & 76.19 &
      23.59 & 32.14 & 81.09 \\
      \midrule
      Random & $\checkmark$ & 18.75 & 33.85 & 56.20 & 17.26 & 32.10 & 86.65 & 488.76 & 738.53 & 50.19 & 111.68 & 159.80
      & 54.04 \\
      Grid & $\checkmark$ & 18.81 & 32.77 & 58.10 & 16.28 & 30.28 & 87.46 & 502.38 & 768.85 & 52.42 & 105.12 & 150.20
      & 55.71 \\
      DINOv2 & $\checkmark$ & 12.70 & 23.09 & 64.15 & 11.78 & 21.91 & 90.17 & 348.93 & 514.19 & 53.52 & 95.56 & 135.48 &
      57.69 \\
      DINOv3 & $\checkmark$ & 10.60 & 19.28 & 65.39 & 11.94 & 22.22 & 90.10 & 337.57 & 503.18 & 54.24 & 88.21 & 124.25 &
      59.38 \\
      WhereMoves (ours) & $\checkmark$ & \textbf{0.84} & \textbf{1.86} & \textbf{92.39} & \textbf{4.00} & \textbf{7.43} & \textbf{97.16} & \textbf{142.02} & \textbf{195.73} & \textbf{61.14} & \textbf{59.47} & \textbf{86.07} & \textbf{70.59}
      \\
      \textit{Gap closed} & & \textcolor{ForestGreen}{\textbf{97.2\%}} & \textcolor{ForestGreen}{\textbf{97.1\%}} &
      \textcolor{ForestGreen}{\textbf{91.3\%}} & \textcolor{ForestGreen}{\textbf{89.6\%}} & \textcolor{ForestGreen}
      {\textbf{89.7\%}} & \textcolor{ForestGreen}{\textbf{89.7\%}} & \textcolor{ForestGreen}{\textbf{70.0\%}} &
      \textcolor{ForestGreen}{\textbf{72.6\%}} & \textcolor{ForestGreen}{\textbf{31.4\%}} & \textcolor{ForestGreen}
      {\textbf{44.5\%}} & \textcolor{ForestGreen}{\textbf{41.5\%}} & \textcolor{ForestGreen}{\textbf{51.6\%}} \\
      \midrule
      Random & \ding{55} & 40.23 & 67.78 & 34.61 & 62.00 & 115.57 & 59.32 & 1502.56 & 2365.48 & 30.63 & 188.99 & 277.81
      & 38.96 \\
      Grid & \ding{55} & 25.11 & 42.48 & 51.19 & 25.34 & 47.10 & 82.06 & 811.41 & 1255.53 & 47.37 & 134.44 & 193.99 &
      50.93 \\
      DINOv2 & \ding{55} & 19.42 & 32.85 & 56.10 & 21.13 & 39.23 & 83.61 & 612.71 & 912.37 & 47.42 & 128.18 & 181.97 &
      51.51 \\
      DINOv3 & \ding{55} & 15.57 & 26.49 & 58.83 & 18.52 & 34.38 & 85.63 & 614.46 & 925.35 & 49.38 & 121.89 & 172.40 &
      53.15 \\
      WhereMoves (ours) & \ding{55} & \textbf{2.44} & \textbf{4.37} & \textbf{85.06} & \textbf{7.17} & \textbf{13.38} & \textbf{94.75} & \textbf{360.11} & \textbf{530.89} & \textbf{54.52} & \textbf{103.28} & \textbf{150.45} & \textbf{61.05}
      \\
      \textit{Gap closed} & & \textcolor{ForestGreen}{\textbf{87.4\%}} & \textcolor{ForestGreen}{\textbf{88.0\%}} &
      \textcolor{ForestGreen}{\textbf{72.6\%}} & \textcolor{ForestGreen}{\textbf{73.6\%}} & \textcolor{ForestGreen}
      {\textbf{73.4\%}} & \textcolor{ForestGreen}{\textbf{74.0\%}} & \textcolor{ForestGreen}{\textbf{45.6\%}} &
      \textcolor{ForestGreen}{\textbf{45.8\%}} & \textcolor{ForestGreen}{\textbf{19.2\%}} & \textcolor{ForestGreen}
      {\textbf{18.9\%}} & \textcolor{ForestGreen}{\textbf{15.7\%}} & \textcolor{ForestGreen}{\textbf{28.3\%}} \\
      \bottomrule
    \end{tabularx}
    \caption{\textbf{Our model selects points and pixel assignments that represent scene motion substantially better than baselines.} We report ADE, FDE, and PWT on held-out sets of our training datasets across all $K$. Both the oracle and our method substantially outperform all baselines suggesting that the point-selection strategies used by existing world models are suboptimal. }
    \label{tab:id-results}
    \vspace{-0.5cm}
  \end{table*}

\subsection{Learning to Select Representative Pixels}
\label{subsec:rep_pts}

We parameterize $f$ using a transformer architecture such that it can predict representative pixels $\mathcal{P}=\{p_1,\ldots,p_k\}$ from the first frame only. $f$ should support different values of $K$ allowing users to choose the number of points according to their desired tradeoff between prediction quality and computational cost.

We take inspiration from prior work in object detection, DETR \cite{carion2020detr}, and formulate point selection as predicting an unordered set of $K$ locations. More specifically, we formulate our model as

$$f_\theta(I;\,q_0,\ldots,q_K)=\{p_1,\ldots,p_K\}$$ 

\noindent where $f_\theta$ is parameterized as a ViT-S initialized from DINOv3. Our model takes in a set of image tokens $I$ and a set of representative tokens $\{q_0\ldots q_K\}$. Note that input tokens $\{q_0\ldots q_K\}$ are learned at the training time and frozen at the inference time. The transformer model maps each of the representative tokens $q_1\ldots q_K$ to a corresponding representative pixel $p_k=(x_k,y_k)$, where $x_k, y_k\in [0,1]$ are normalized pixel location. The background token $q_0$ represents static or filtered pixels we wish for our model not to focus on (analogous to a register \cite{darcet2024vision}), and thus we do not predict a pixel location for it.




Because the predicted points $\mathcal P$ and ground-truth cluster centers $\mathcal{M}$ are both unordered sets, there is no predefined correspondence between them. Thus, during training, we use Hungarian matching \cite{kuhn1955hungarian, carion2020detr} to assign each $p_k$ to a corresponding $m_{k'}$ while minimizing the total distance between matched pairs. We use the Smooth $L_1$ loss both for matching and to regress the predicted locations. 

We train jointly across $K\in \{4,8,16,32,64,128,256\}$ sampled randomly from uniform distribution. At inference time, depending on the budget, we can use any $4 \leq K\leq256$ by providing the image patches together with $q_0\ldots q_K$. This enables the model to interpolate to point budgets not explicitly seen during training.

\begin{table*}[t]
      \centering
      \small
      \setlength{\tabcolsep}{0.75pt}
      \begin{tabularx}{\textwidth}{@{}lc*{12}{>{\centering\arraybackslash}X}@{}}
        \toprule
        & & \multicolumn{3}{c}{2D} & \multicolumn{9}{c}{3D} \\
        \cmidrule(lr){3-5}\cmidrule(lr){6-14}
        & & \multicolumn{3}{c}{TAP-Vid RGB-Stacking}
        & \multicolumn{3}{c}{CMU Panoptic}
        & \multicolumn{3}{c}{LIBERO Spatial/Object}
        & \multicolumn{3}{c}{Stereo4D} \\
        \cmidrule(lr){3-5}\cmidrule(lr){6-8}\cmidrule(lr){9-11}\cmidrule(lr){12-14}
        Method & \shortstack{Oracle \\assignment}
               & ADE $\downarrow$ & FDE $\downarrow$ & PWT $\uparrow$
               & ADE $\downarrow$ & FDE $\downarrow$ & PWT $\uparrow$
               & ADE $\downarrow$ & FDE $\downarrow$ & PWT $\uparrow$
               & ADE $\downarrow$ & FDE $\downarrow$ & PWT $\uparrow$ \\
        \midrule
        \rowcolor[gray]{0.9} Oracle selection & $\checkmark$
               & 4.83 & 8.94 & 70.35
               & 31.39 & 50.46 & 77.80
               & 3.15 & 5.36 & 98.79
               & 310.70 & 584.97 & 37.49 \\
        \midrule
        Random & $\checkmark$
               & 12.07 & 23.01 & 47.84
               & 95.26 & 164.88 & 57.43
               & 51.22 & 97.96 & 68.37
               & 743.96 & 1447.06 & 11.90 \\
        Grid & $\checkmark$
               & 11.58 & 22.31 & 48.57
               & 96.04 & 165.56 & 56.94
               & 50.14 & 99.79 & 69.68
               & 752.37 & 1454.80 & 11.82 \\
        DINOv2 & $\checkmark$
               & 10.94 & 20.66 & 51.49
               & 96.84 & 167.22 & 56.77
               & 23.47 & 45.31 & 83.34
               & 734.68 & 1420.07 & 12.36 \\
        DINOv3 & $\checkmark$
               & 11.78 & 21.85 & 47.61
               & 95.13 & 164.32 & 57.25
               & 25.69 & 50.79 & 82.42
               & 727.05 & 1406.40 & 12.36 \\
        WhereMoves (ours) & $\checkmark$
               & \textbf{8.70} & \textbf{16.47} & \textbf{56.96}
               & \textbf{52.01} & \textbf{86.94} & \textbf{69.80}
               & \textbf{14.39} & \textbf{27.54} & \textbf{91.62}
               & \textbf{584.65} & \textbf{1111.05} & \textbf{21.63} \\
        \textit{Gap closed} & &
               \textcolor{ForestGreen}{\textbf{36.6\%}} & \textcolor{ForestGreen}{\textbf{35.7\%}} & \textcolor{ForestGreen}{\textbf{29.0\%}}
               & \textcolor{ForestGreen}{\textbf{67.6\%}} & \textcolor{ForestGreen}{\textbf{68.0\%}} & \textcolor{ForestGreen}{\textbf{60.7\%}}
               & \textcolor{ForestGreen}{\textbf{44.7\%}} & \textcolor{ForestGreen}{\textbf{44.5\%}} & \textcolor{ForestGreen}{\textbf{53.6\%}}
               & \textcolor{ForestGreen}{\textbf{34.2\%}} & \textcolor{ForestGreen}{\textbf{36.0\%}} & \textcolor{ForestGreen}{\textbf{36.9\%}} \\
        \midrule
        Random & \ding{55}
               & 12.44 & 23.56 & 46.22
               & 100.96 & 175.08 & 56.02
               & 80.42 & 151.90 & 52.44
               & 811.84 & 1581.58 & 8.64 \\
        Grid & \ding{55}
               & 11.72 & 22.49 & 48.07
               & 99.62 & 172.00 & 56.17
               & 62.39 & 121.66 & 63.24
               & 760.25 & 1470.11 & 11.57 \\
        DINOv2 & \ding{55}
               & 11.15 & 20.90 & 50.69
               & 99.45 & 171.07 & 55.94
               & 37.15 & 67.93 & 75.38
               & 744.06 & 1437.73 & 12.08 \\
        DINOv3 & \ding{55}
               & 12.07 & 22.39 & 47.03
               & 99.75 & 171.24 & 55.93
               & 39.12 & 73.40 & 74.43
               & 735.72 & 1423.61 & 12.06 \\
        WhereMoves (ours) & \ding{55}
               & \textbf{10.84} & \textbf{20.75} & \textbf{51.37}
               & \textbf{73.23} & \textbf{124.37} & \textbf{64.98}
               & \textbf{29.30} & \textbf{55.57} & \textbf{82.64}
               & \textbf{654.42} & \textbf{1254.10} & \textbf{17.89} \\
        \textit{Gap closed} & &
               \textcolor{ForestGreen}{\textbf{5.0\%}} & \textcolor{ForestGreen}{\textbf{1.3\%}} & \textcolor{ForestGreen}{\textbf{3.5\%}}
               & \textcolor{ForestGreen}{\textbf{38.5\%}} & \textcolor{ForestGreen}{\textbf{38.7\%}} & \textcolor{ForestGreen}{\textbf{40.7\%}}
               & \textcolor{ForestGreen}{\textbf{23.1\%}} & \textcolor{ForestGreen}{\textbf{19.8\%}} & \textcolor{ForestGreen}{\textbf{31.0\%}}
               & \textcolor{ForestGreen}{\textbf{19.1\%}} & \textcolor{ForestGreen}{\textbf{20.2\%}} & \textcolor{ForestGreen}{\textbf{22.8\%}} \\
        \bottomrule
      \end{tabularx}
      \caption{\textbf{Our model learns transferable representations of \textit{where} future motion occurs that generalize across datasets.} We evaluate zero-shot trajectory performance at $K=8$ across several datasets, achieving substantial improvements over the baselines. These results suggest that our model has a strong understanding of future motion that enables zero-shot generalization to unseen datasets and domains.}
      \label{tab:zero-shot-k8-results}
      \vspace{-0.5cm}
\end{table*}
\begin{figure}[t]
  \centering
  
  \vspace{-0.25cm}
  \includegraphics[width=\columnwidth]{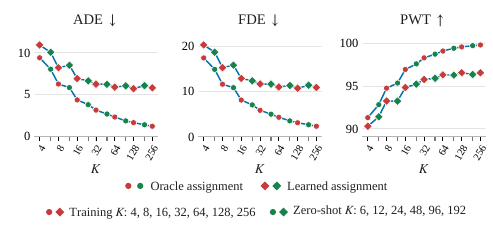}
  \vspace{-0.95cm}

  \caption{\textbf{Structuring our task as set prediction and segmentation of a learned feature space allows our model to interpolate easily between $K$ values.} We plot the ADE, FDE, and PWT averaged across the four in-distribution datasets for all evaluation $K$. 
    \vspace{-0.2in}
    }
  \label{fig:zs_curve}

\end{figure}
\subsection{Learning to Segment Motion Groups}
\label{subsec:segmentation}
In some settings, we may only have the computational budget to predict $K$ distinct trajectories, while a downstream task, e.g., a robot policy, requires $N>K$ point trajectories. To bridge this gap, we additionally predict, for every pixel, which of $\mathcal{P} = \{p_1\ldots p_K\}$ is expected to have the most similar future motion, or whether the pixel should instead be assigned to the background. Conceptually, this partitions the image into $K+1$ motion groups: one for each selected $p_k$ and one for background pixels.

Standard per-pixel classifiers are poorly suited to this setting because its output dimension would depend on $K$. Moreover, we would like the model to generalize to values of $K$ that were not explicitly trained on. Thus, we formulate this problem as segmentation in a learned feature space \cite{cheng2021per} optimized with a contrastive loss. We extend our model to predict an embedding $e_k \in \mathbb{R}^D$ for each token including background and an embedding $z_{i,j} \in \mathbb{R}^D$ for each pixel (predicted as $z\in\mathbb{R}^{H\times W\times D}$ like in Maskformer \cite{cheng2021per}):

$$f_\theta(I;\,q_0,\ldots,q_K)=\Big(e_0, \{(p_1,e_1),\ldots,(p_K,e_K)\},z\Big)$$ 


Each pixel was mapped to one representative in the clustering stage. We aim to learn embeddings $e$ and $z$ such that each pixel's embedding $z_{i,j}$ is closest to its own representative pixel's token embedding $e_k$ using cosine similarity. Hence, we use the contrastive InfoNCE loss \cite{oord2018representation} to optimize $z$. We use the corresponding representative pixel's embedding $e_k$ as the positive example while negatives are all other representative pixel embeddings $e_{k'}$ (for all $k' \neq k$) along with all other pixel embeddings $z_{i',j'}$ (for all $(i',j')$ not assigned to the $k$'th representative). More formally, we minimize the following loss for all pixels:

$$
\mathcal L_{i,j} = -\log
\frac{\exp({z_{i,j}}^T e_k/\tau)}
{
\hspace{-.13in} \displaystyle\sum_{k' \in \{0...K\}}{\hspace{-.18in}\exp({z_{i,j}}^T e_{k'}/\tau) +
\hspace{-.05in}\displaystyle\sum_{\hspace{-.05in}(i',j')}{\exp{({z_{i,j}}^T z_{i',j'}/\tau)}}
}}
$$

In practice, we randomly sample only 1024 negative pixel embeddings $Z_{i',j'}$ to reduce the loss's compute.

At inference time, we assign each pixel $(i,j)$ to a motion group via $\hat{k}_{i,j}=\arg\max_{k\in\{0,\ldots,K\}} {z_{i,j}}^{T}e_k$, where $k=0$ denotes the background. To condition a policy on $N>K$ trajectories, we select $N-K$ additional pixels from the non-background motion groups in addition to the $K$ representative pixels. We allocate the $N-K$ additional pixels as evenly as possible across the $K$ motion groups, assigning remainders to larger groups. Within each group $k$, we select the allocated number of additional pixels with the highest similarity ${z_{i,j}}^{T}e_k$. We then copy the corresponding representative pixel’s displacement trajectory to those pixels.

\section{Experiments}
\label{sec:experiments}
We trained our model (initialized with DINOv3 ViT-S) on over 5.5M images sampled from almost 232,000 videos from datasets listed in Table \ref{tab:dataset_stats}. We trained it on eight NVIDIA 6000 Ada GPUs for 32 hours. The details are provided in Appendix \ref{subsubsec:wheremoves_impl}.

We evaluate our method along two main axes. First, we measure how well a limited set of $K$ selected points and our learned assignment captures the distribution of future motions in a scene. Second, we evaluate if anticipating where motion will occur improves the informativeness and efficiency of point trajectory WAMs for robotic control.

\subsection{Trajectory Evaluation and Results}
\label{subsec:traj_met_bl}

\noindent \textbf{Trajectory Metrics and Baselines. } To evaluate trajectory quality, we report ADE, FDE, and PWT following several prior works \cite{zhang2026molmomotion, thakkar2026forecasting, bharadhwaj2026motionforesight, hung20263pointr}. \textit{Average Displacement Error (ADE)} measures the Euclidean distance between the ground truth trajectory and the predicted trajectory. \textit{Final Displacement Error (FDE)} measures the Euclidean distance between the predicted point and the ground truth point at the last timestep of the trajectory. \textit{Points Within Threshold (PWT)} measures the fraction of predicted points always closer than a threshold $\delta$ to the ground truth. For 2D trajectories, we average over $\delta_{\text{px}} \in \{1,2,4,8,16\}$ \cite{thakkar2026forecasting}. Similarly, for 3D trajectories, we average over $\delta_{\text{cm}} \in \{1,2,5,10,20\}$ \cite{zhang2026molmomotion}. 

Because we are evaluating predictions of representative pixel locations and do not want the quality of generated trajectories to confound our results, we directly retrieve the corresponding ground truth trajectories for all trajectory experiments and baselines. We use the trajectories of the selected point locations as our "predicted" trajectories, and the set of trajectories after filtering as our "ground truth" trajectories. 
  \begin{table}[t]
    \centering
    \small
    \setlength{\tabcolsep}{1pt}
    \begin{tabularx}{\columnwidth}{@{}l*{5}{>{\centering\arraybackslash}X}@{}}
        \toprule
        & \multicolumn{2}{c}{GFLOPs} & \multicolumn{2}{c}{Time (ms)} & \\
        \cmidrule(lr){2-3}\cmidrule(lr){4-5}
        Method & Gen. & Sel. & Gen. & Sel. & Succ.\\
        \midrule
        \rowcolor{black!8}
        Base DP (no traj.) & -- & -- & -- & -- & 23.4\% \\
        \midrule
        & \multicolumn{5}{c}{$K=8$} \\
        \cmidrule(lr){2-6}
        Random & 21.1 & $\sim$0 & 4.3 & $\sim$0 & 5.8\% \\      
        Grid & 21.1 & $\sim$0 & 4.3 & $\sim$0 & 1.2\% \\
      DINOv2 & 21.1 & 191.8 & 4.3 & 87.7 & 13.8\% \\
      DINOv3 & 21.1 & 137.4 & 4.3 & 66.8 & 12.9\% \\
      SAM 3 & 21.1 & 21,895.2 & 4.3 & 2241.1 & 9.3\% \\
      WhereMoves (ours) & 21.1 & 10.7 & 4.3 & 2.7 & \textbf{54.3\%} \\
      \textit{WhereMoves + lang. } & \textit{21.1} & \textit{21.6} & \textit{4.3} & \textit{3.2} & \textit{57.3\%} \\

      \midrule
      & \multicolumn{5}{c}{$K=256$} \\
      \cmidrule(lr){2-6}
      Random & 144.8 & $\sim$0 & 13.5 & $\sim$0 & 21.9\% \\
      Grid & 144.8 & $\sim$0 & 13.5 & $\sim$0 & 22.9\% \\
      DINOv2 & 144.8 & 212.0 & 13.5 & 193.3 & 23.7\% \\
      DINOv3 & 144.8 & 150.7 & 13.5 & 181.4 & 22.9\% \\
      SAM 3  & 144.8 & 21,895.2 & 13.5 & 2241.1 & 29.2\% \\
      Random $2048\!\to\!256$ & 1,644.6 & $\sim$0 & 157.8 & $\sim$0 & 49.8\% \\
      Grid $2048\!\to\!256$ & 1,644.6 & $\sim$0 & 157.8 & $\sim$0 & 50.7\% \\
      WhereMoves (ours) & 144.8 & 47.8 & 13.5 & 3.9 & \textbf{56.7\%} \\
     \textit{WhereMoves + lang.} & \textit{144.8} & \textit{60.8} & \textit{13.5} & \textit{4.5} & \textit{58.4\%} \\

      \bottomrule
    \end{tabularx}
    
    \caption{\textbf{Our learned trajectory selection substantially outperforms baselines in success rate, efficiency, or both.} We report generation and selection cost, in GFLOPs and milliseconds on an RTX 3090. We also report success rate on Robocasa. Our findings suggest that learning \textit{where} motion occurs can \textit{improve} trajectory-conditioned policies and make their world models \textit{faster}.}
    \label{tab:robocasa-cost-accuracy}
    \vspace{-0.5cm}
  \end{table}

Since we select a subset of pixels but want to show how well it represents the dense scene's motion, we assign each ground-truth trajectory to a selected trajectory before taking the ADE/FDE/PWT using two settings. \textit{Oracle assignment} assigns ground truth trajectories to the corresponding selected trajectory closest in ADE, isolating selection quality without depending on any learned assignment. \textit{Learned assignment} assigns based on cosine similarity using predicted motion group embeddings. While we expect this to perform worse than oracle assignment, it is more realistic because it only depends on the image and $K$. We compare against random sampling, grid selection, and by clustering DINOv2/3 features \cite{oquab2023dinov2, simeoni2025dinov3}. We detail non-oracle assignment for baselines in Appendix \ref{subsec:baselines}. We also show oracle selection as an upper bound of ADE. This directly uses cluster centers (similar to our training supervision but on validation).


\noindent \textbf{In-Distribution Trajectory Results. }We evaluate on held-out sets of our training datasets from Table \ref{tab:dataset_stats}. We average over 13 point budgets for each dataset, including intermediate values not used during training:  $K \in \{4,\allowbreak 6,\allowbreak 8,\allowbreak 12,\allowbreak 16,\allowbreak 24,\allowbreak 32,\allowbreak 48,\allowbreak 64,\allowbreak 96,\allowbreak 128,\allowbreak 192,\allowbreak 256\}$.

Results comparing our model to baselines are presented in Table \ref{tab:id-results}. Most notably, we perform \textit{far better} than baselines. Many world models use the same selection strategies as our baselines \cite{lee2026mu_0, hung20263pointr, boduljak2026happens, xu2025flow}, so our substantially superior results suggest that they may be sub-optimally representing scene motion. However, the fact that 1) our method is far from oracle on datasets with more challenging forms of motion (i.e. Syn4D), and 2) learned assignment can weaken our results, suggest that our method is far from perfect. In addition, we showcase in Figure \ref{fig:zs_curve} that structuring this problem as set prediction and segmentation in a learned feature space enables our model to interpolate to values of $K$ we do not train on. 

\begin{figure}[t]
  \centering
  \includegraphics[width=\columnwidth]{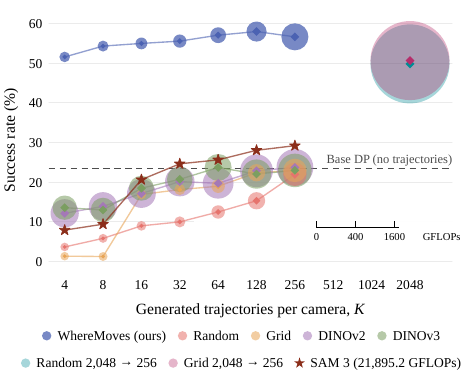}
    \vspace{-0.75cm}
  \caption{\textbf{Our learned selector and upsampling preserve task success across all $K$, while baselines fail at low $K$. }We plot success rates on Robocasa as the number of generated trajectories per camera as $K$ increases. The area of the translucent disk represents the sum of generation and selection costs in GFLOPs. SAM 3 is labeled without disks as its large computational cost (22,040.0 GFLOPs) would otherwise dominate the visualization.}
  \label{fig:robot-pareto}
  \vspace{-0.5cm}

\end{figure}
\noindent \textbf{Out-of-Distribution Trajectory Results. } 
We also evaluate at $K=8$ on TAP-Vid RGB Stacking \cite{doersch2022tap}, CMU Panoptic \cite{Joo_2015_ICCV}, LIBERO \cite{liu2023libero}, and Stereo4D \cite{jin2025stereo4d} for zero-shot performance on out-of-distribution datasets, without training or fine-tuning on any of them. Results comparing our model to baselines are presented in Table \ref{tab:zero-shot-k8-results}. Our strong improvements suggest our model has learned general representations of future motion that may transfer across scenes and objects. Note that this is especially interesting because 1) we finetune exclusively on synthetic data but generalize to real-world settings and 2) many evaluated object motions and scene types are not seen in the training data. 


\subsection{Trajectory-conditioned Robotics Experiments}

\textbf{Robocasa \cite{nasiriany2024robocasa}. } We aim to investigate how our point selection model's predictions can impact success rate and point trajectory generation compute at several different $K$. We train a point trajectory WAM (described in Appendix) that supports $K=1...2048$ for three cameras, anticipating 32 steps of the future at 20 Hz. In addition, we train a multi-task diffusion policy for all 24 tasks that predicts actions for a 32 step horizon, conditioned on 256 generated trajectories per camera. Following standard practice \cite{xu2025flow}, we filter static trajectories (in our case, using a 1mm motion threshold) and randomly sample from the remaining pixels.

  \begin{table}[t]
    \centering
    \small
    \setlength{\tabcolsep}{0pt}
\begin{tabularx}{\columnwidth}{
    @{}l
    >{\hsize=1.3\hsize\centering\arraybackslash}X
    *{3}{>{\hsize=0.9\hsize\centering\arraybackslash}X}
    @{}
}    \toprule
      & \multicolumn{4}{c}{$K=8$} \\
      \cmidrule(lr){2-5}
      Method & \shortstack{Pick\&Place} & Pouring & Drawer & Cloth \\
      \midrule
      Random & 0\% & 0\% & 0\% & 0\% \\
      Grid & 0\% & 0\% & 0\% & 0\% \\
      DINOv2 & 0\% & 0\% & 10\% & 0\% \\
      DINOv3 & 0\% & 0\% & 5\% & 0\% \\
      WhereMoves (ours) & \textbf{100\%} & \textbf{90\%} & \textbf{85\%} & \textbf{85\%} \\
      \textit{WhereMoves + lang.} & \textit{100\%} & \textit{100\%} & \textit{80\%} & \textit{90\%} \\
    
      \midrule
      & \multicolumn{4}{c}{$K=128$} \\
      \cmidrule(lr){2-5}
     \rowcolor[gray]{0.9} $1024 \rightarrow128$ \cite{xu2025flow} & 100\% & 95\% & 95\% & 90\% \\
      Random & 0\% & 0\% & 0\% & 0\% \\
      Grid & 0\% & 0\% & 5\% & 0\% \\
      DINOv2 & 0\% & 0\% & 0\% & 0\% \\
      DINOv3 & 0\% & 0\% & 0\% & 0\% \\
      WhereMoves (ours) & \textbf{95\%} & \textbf{95\%} & \textbf{75\%} & \textbf{85\%} \\
      \textit{WhereMoves + lang.} & \textit{90\%} & \textit{100\%} & \textit{80\%} & \textit{90\%} \\

      \bottomrule
    \end{tabularx}
    \caption{\textbf{Im2Flow2Act off-the-shelf policy results.} We evaluate on the four Im2Flow2Act tasks using 20 rollouts each. This suggests our method could apply to externally trained policies as well. }
    \label{tab:im2flow2act-robot}
      \vspace{-0.5cm}

  \end{table}

We also train a variant of our model conditioned on task captions to explore language conditioning. We use the same baselines as Section \ref{subsec:traj_met_bl}, in addition to two more baselines. (1) Because Robocasa provides text labels for actions, we explore if extracting objects of interest (using Qwen 0.6B) and segmenting them with SAM 3 \cite{carion2026sam} is sufficient. (2) In addition, we \textit{oversample} 2048 trajectories using random and grid selection, and then rank trajectories by total motion over time to select the top 256. This enables us to investigate if identifying moving objects alone is sufficient. We also train a diffusion policy (Base DP) that is not conditioned on trajectories for comparison. Additional training details are in Appendix \ref{subsec:impl}.  

We report success rate over 50 rollouts for each of the 24 tasks at $K\in \{4,8,16,32,64,128,256\}$  in Fig. \ref{fig:robot-pareto} and Tab. \ref{tab:robocasa-cost-accuracy}. We also report GFLOPs and inference time for generation and selection on an NVIDIA RTX 3090. 

Our core finding is that our method has substantially greater the success rate of heuristic, feature clustering, or segmentation-based baselines. In addition, we outperform heuristic selection even when it is allowed to generate much larger numbers of trajectories (i.e. oversampling) despite using \textit{under a tenth of the generation compute}. Similarly, we demonstrate that generating very few trajectories (i.e. 4 or 8) and upsampling using our learned motion group embeddings performs very close to the full 256 trajectories, and still strongly outperforms baselines. In addition, this reduces the compute for generation by almost $7 \times$. This suggests on many tasks, policies may only need distinct motion from a few points to perform well. 

\noindent \textbf{Im2Flow2Act \cite{xu2025flow}. } In this case, we explore if our selection and upsampling will work on a \textit{pretrained} policy. We directly use Im2Flow2Act's released point trajectory generator and policy conditioned on $K=128$ trajectories without any modification. Due to its convolutional architecture, their pretrained generator does not support variable $K$ and is fixed at $K_{\text{WAM}}=1024$ (which they later filter down to $K_{\text{policy}}=128$). To forecast futures for our selected pixels (which may be less than 1024), we start with Im2Flow2Act’s uniform grid of 1024 pixels and replace the grid points nearest to our selected pixels with the selected pixel coordinates. We run the generator, discard the $(1024-K)$ trajectories we did not select, upsample to $128$ points if $K<128$, and feed them to the policy. We use the same baselines as Section \ref{subsec:traj_met_bl}, in addition to our language-conditioned model, and report results at $K=128$ and $K=8$ upsampled to 128 on their four tasks (pick and place, pouring water from a cup, drawer opening, and folding a cloth in half), using 20 rollouts each. 

We observe similar results to Robocasa with Im2Flow2Act in Table \ref{tab:im2flow2act-robot}, outperforming baselines by wide margins. Note that we use their policy \textit{off-the-shelf} and do not make any changes. Our strong performance, even with upsampling, suggests that we can decouple the number of generated trajectories from the policy's required input count even for independently trained policies. This experiment shows that a smaller number of trajectories are sufficient, but due to the pretrained convolutional generator, we do not actually reduce the compute.





\section{Discussion}
\label{sec:discussion}
In this work, we introduced an approach to anticipate \textit{where} future motion will occur. Our approach predicts the representative pixels in a scene and per-pixel motion groupings to ensure the generated motion is more \textit{informative} for downstream tasks, and far more \textit{efficient} to generate. While our model results in far better trajectory error and success rates, there are still some limitations. 

Although our model performs well with learned assignment, with oracle assignment there is a much better improvement. The gap between oracle and learned assignments appear to widen particularly at high $K$. Similarly, we observe that our model can sometimes fail to place points accurately on very small regions or near borders. These may be due to the small dimensionality of ViT-S (384), which is smaller than the number of values in a corresponding image patch (768). This may limit our model's ability to represent fine details or objects. We hope that future works will combine our work with insights from the localization and segmentation literature to address this issue. 

Our work also opens up several interesting questions. For example, our method primarily selects points based on how they represent the distinct motions of the scene. However, in practice, not every distinct motion is equally relevant. Future work can explore which motion groups are most useful to the policy, and use that to select better points, or design a superior upsampling strategy (rather than assigning each motion group an even number of points). In addition, our work can potentially be extended to other modalities used in world modelling. For example, is every pixel, patch, or feature dimension necessary when generating the future as a video or visual representation? 

\section*{LLM Usage Statement}
In this work, we primarily used LLMs to write the code, but we reviewed code manually. LLMs were also used to help refine figures and clarify text. We note that this was primarily used as a light edit and \textit{not} to generate text/figures from scratch. In addition, we used LLMs to review our paper and identify potential blind spots in writing, method, experiments, or related works. LLMs were \textit{not} used to come up with ideas for motivation, method, or experiments. The authors take full responsibility for any content in the paper (after all, we did write it). 

\section*{Acknowledgments} This work was partially funded by research awards from Toyota, Google, the UC Noyce Initiative, the UC CITRIS program, and NSF CAREER Award No. 2339898.


{
    \small
    \bibliographystyle{ieeenat_fullname}
    \bibliography{main}
}
\appendix
\section{Additional Experimental Details}
\subsection{Evaluation Details}
\label{subsec:baselines}
\textbf{Gap closed.} We report how much of the gap our model closes between the best baseline and the oracle. Mathematically, this can be written as $$\text{Gap closed} =\frac{\text{Ours}-\text{Best baseline}}{\text{Oracle}-\text{Best baseline}}\times100\%$$
\textbf{Our model. } We use the $K$ predicted point locations for centers. Also, we use the learned feature map for pixel-to-center assignment as described in Section \ref{subsec:segmentation}.\\
\textbf{Oracle. } This is the upper bound for a given $K$. The selected points are the locations from clustering in Sec. \ref{subsec:data}. For our pixel-to-center assignment, we assign each pixel to its corresponding cluster medoid. Note that this is equivalent to selecting the center with the minimum ADE, and thus for this baseline oracle assignment and non-oracle assignment are equivalent. \\
\textbf{Random. } We randomly sample $K$ points to be our selected points. For the non-oracle pixel-to-center assignment, we randomly assign each pixel to one of the $K$ centers.\\
\textbf{Grid. } We evenly partition the image into $K$ patches and take each point closest to the patch center to be our selected points. For the non-oracle pixel-to-center assignment, we assign each pixel to the center corresponding to its patch. \\
\textbf{DINOv2/3. } We extract patch-level features from the ViT-S vision encoder and cluster into $K$ clusters. The patch selected as the medoid's 9th pixel (out of 16 pixels in a patch) is used as the selected center. For non-oracle pixel-to-center assignment, we assign all pixels of patches in a cluster to the corresponding center. \\
\textbf{SAM 3. } We first use Qwen3 0.6B to parse the action labels in Robocasa for potential objects of interest. We condition SAM 3 on the selected objects, in addition to the robot arm and gripper. We then do grid selection on the bounding boxes and project points outside the masks inside them.  \\
\textbf{2048$\bm{\rightarrow}$256 Random \& Grid. } We do the Random or Grid selection respectively, but for $K=2048$. Then, we rank the points by the amount of motion and condition the policy on the top 256. \\

\subsection{Datasets}
  \subsubsection{Training \& In-Distribution Evaluation}
  \textbf{Im2Flow2Act. } We train on the released datasets used for their policy and flow-generator. We evaluate on the
  videos in their evaluation set. Note we do not train on their TAPIR tracks, but rather extract dense ground-truth
  tracks from the simulator. We use the released images at $256\times256$. For training, we sample queries every 10
  sampled frames and use all remaining frames until the end of the episode. \\
  \textbf{RoboCasa. } We train on the MimicGen set, and evaluate on the human demonstrations (across all tasks for
  both). We use the official images rendered at $128\times128$. We construct 33-state windows with a query stride of 10
  states. \\
  \textbf{SynthVerse. } We train on the Embodied and Human train sets, and evaluate on the respective held-out
  benchmarks. We resize images to $160\times120$, $256\times256$, and $320\times180$. $160\times120$ and $320\times180$
  are padded to $160\times128$ and $320\times192$, respectively, to accommodate $16\times16$ patches. We use 49-frame windows with a query stride of 20 frames. \\
  \textbf{Syn4D. } We train on the released dataset (holding out videos in the ``castle'' and ``village'' scenes for
  evaluation). We resize images to $640\times360$, and pad to $640\times368$ to accommodate $16\times16$ patches. We use
  33-frame windows with a query stride of 10 frames. 
  \subsubsection{Out-of-Distribution Evaluation}
  \textbf{TAP-Vid RGB-Stacking. } We evaluate on the released synthetic manipulation videos, using their provided
  ground-truth 2D point tracks and $256\times256$ images. We sample three 33-frame windows per video, starting at zero-
  indexed frames 0, 108, and 217. \\
  \textbf{CMU Panoptic. } We evaluate on several real-world sequences from the haggling, musical instruments, range of
  motion, special events, toddler, and ultimatum subsets. To ensure detailed tracks, we evaluate only on sequences that
  have body, face, and hand tracks. We use camera $00\_00$ and resize images to $480\times270$. Images are padded to $480\times272$. We use eligible 33-frame windows with a query stride of 33 frames. \\
  \textbf{LIBERO. } We evaluate on the released demonstrations across all 20 tasks in the Spatial and Object suites. We
  replay the demonstrations in the simulator to extract dense ground-truth 3D tracks and render $128\times128$ images
  from the agentview camera. We sample three 33-state windows per demonstration, with query starts evenly spaced from
  the first state to the last valid window start. \\
  \textbf{Stereo4D. } We evaluate on real-world videos from the released test split using MolmoMotion's trajectory
  subset and apply an additional 5\,mm motion threshold. We resize the processed $512\times512$ images to
  $256\times256$. We select one 33-frame window per clip, starting at the earliest annotated object motion, shifted
  earlier when necessary to fit the full window within the clip. \\
  For TAP-Vid, LIBERO, and Stereo4D, the DINOv2/3 baselines resize images to $448\times448$ to have enough patches for clustering.

\subsection{Metrics}
\textbf{Average Displacement Error (ADE)} measures the Euclidean distance between the ground truth trajectory and the predicted trajectory.\\ 
\textbf{Final Displacement Error (FDE)} measures the Euclidean distance between the predicted point and the ground truth point at the last timestep of the trajectory. \\
\textbf{Points Within Threshold (PWT)} measures the fraction of predicted points within given thresholds of the ground truth. For 2D trajectories, we use $\delta \in \{1,2,4,8,16\}$, where $\delta$ represents Euclidean distance in pixel space \cite{thakkar2026forecasting}. Similarly, for 3D trajectories,  we use $\delta \in \{1,2,5,10,20\}$, where $\delta$ represents Euclidean distance in centimeters \cite{zhang2026molmomotion}. 

\subsection{Implementation Details}
\label{subsec:impl}
\subsubsection{WhereMoves Model}
\label{subsubsec:wheremoves_impl}
We initialize the model using the same architecture and weights as DINOv3 ViT-S, including the CLS token and registers. We fully finetune the model. We apply 2D RoPE to image patches only, and apply \textit{no} positional embedding to the point tokens. We exclude both padded pixels and pixels without valid trajectories from any part in the InfoNCE loss. We also do not use the InfoNCE loss till iter 6250, and linearly increase its weight from 0 to 0.2 from iter 6250 to 10000. 

We intentionally place a different combination of $(\text{dataset}, K)$ on each GPU to mix gradients from different resolutions, $K$ values, and image content in a single optimizer step. We find this crucial to improving zero-shot generalization for both $K$ and domain. 

When training our language-conditioned variant, our only change is that we additionally project CLIP ViT-B's text tokens and jointly attend over them with the image, point, CLS, and register tokens. 
\begin{table}[t]
\centering
\small
\begin{tabular}{@{}ll@{}}
\toprule
\textbf{Setting} & \textbf{Value} \\
\midrule
\multicolumn{2}{@{}l}{\textit{Architecture}} \\
Motion group embedding dim. & $D=8$ \\
Trainable parameters & 22,477,962 \\
\midrule
\multicolumn{2}{@{}l}{\textit{Contrastive learning}} \\
Temperature & $\tau=0.07$ \\
InfoNCE loss weight & $0.2$\\
\midrule
\multicolumn{2}{@{}l}{\textit{Training and optimization}} \\
Training duration & 2 epochs (301,470 iters.) \\
GPUs & 8 \\
Batch size & 32 per GPU (256 global) \\
Optimizer & AdamW \\
$(\beta_1,\beta_2)$ & $(0.9,0.95)$ \\
$\epsilon$ & $10^{-8}$ \\
Weight decay & $0.05$ \\
Peak learning rate & $10^{-4}$ \\
Learning-rate warmup & 1,250 steps, linear \\
Learning-rate decay & Linear to $5\times10^{-5}$ \\
Gradient clipping & Global norm to $1.0$ \\
Precision & FP32 parameters, BF16 activations \\
\bottomrule
\end{tabular}
\caption{Hyperparameters of WhereMoves.}
\label{tab:selector_config}
\end{table}

\subsubsection{Robocasa Trajectory-conditioned Policy}
  We train a Transformer diffusion policy jointly across all 24 RoboCasa
  tasks. The policy is conditioned on the two most recent camera observations, each from three cameras, robot proprioception, and 256 point trajectories per camera. We initialize a separate ResNet-18 encoder for each camera using ImageNet weights and jointly train all policy parameters.

  We train on the 1200 human demos released in Robocasa and also only condition on trajectories from these demos. We do not condition on trajectories with less than 1mm movement over the entire trajectory. We did this because, like Im2Flow2Act \cite{xu2025flow}, we found that training the policy on informative motion improves the downstream performance. Like Im2Flow2Act's GridFlow baseline, we found that skipping filtering during training causes the policy to underperform.  Beyond this, we simply randomly sample 256 valid trajectories per camera at train time. 
  
  Each trajectory contains the current point position relative to the
  end-effector and 32 future offsets relative to the current point, expressed
  in the current robot camera frame. We scale the present point by $0.25$\,m
  and future displacements by $0.05$\,m, respectively. A four-block Perceiver compresses the trajectories into 16 latent tokens. We add residual cross-attention between the trajectory latents and the action after every action Transformer block.

  We train on simulator-ground-truth trajectories using the standard DDPM
  noise-prediction objective. At inference, the policy predicts 32 actions
  and executes the first 16 before replanning. We use the same frozen policy
  for all point budgets.

  \begin{table}[t]
  \centering
  \small
  \begin{tabular}{@{}ll@{}}
  \toprule
  \textbf{Setting} & \textbf{Value} \\
  \midrule
  \multicolumn{2}{@{}l}{\textit{Architecture}} \\
  Action Transformer & 12 layers, width 512, 8 heads \\
  Trajectory Perceiver & 4 blocks, 16 latents, width 512 \\
  Trainable parameters & 116.3M \\
  Obs./pred./exec. horizon & 2 / 32 / 16 \\
  Diffusion steps & 100 \\
  \midrule
  \multicolumn{2}{@{}l}{\textit{Training and optimization}} \\
  Training demonstrations & 1,198 across 24 tasks \\
  Training duration & 50,000 steps \\
  Selected EMA checkpoint & Step 40,000 \\
  GPUs / global batch size & 4 / 256 \\
  Optimizer & AdamW \\
  $(\beta_1,\beta_2)$ & $(0.9,0.95)$ \\
  Weight decay & 0 \\
  Vision learning rate & $10^{-5}$ \\
  Denoiser and trajectory learning rate & $5\times10^{-5}$ \\
  Gradient clipping & Global norm to $1.0$ \\
  \bottomrule
  \end{tabular}
  \caption{Hyperparameters of the RoboCasa trajectory-conditioned policy.}
  \label{tab:policy_config}
  \end{table}
  \begin{table}[t]
  \centering
  \small
  \begin{tabular}{@{}ll@{}}
  \toprule
  \textbf{Setting} & \textbf{Value} \\
  \midrule
  \multicolumn{2}{@{}l}{\textit{Architecture}} \\
  Image encoder & DINOv3 ViT-S/16, ft \\
  Text encoder & CLIP ViT-B/32, frozen \\
  Trajectory Transformer & 6 layers, 768 dim, 12 heads \\
  Feedforward expansion & $4\times$ \\
  Scene patch size & $8\times8$ pixels \\
  Scene tokens & 256 per camera \\
  Parameters, excluding frozen CLIP & 118.5M \\
  Observation / prediction horizon & 2 / 32 \\
  \midrule
  \multicolumn{2}{@{}l}{\textit{Training and optimization}} \\
  Training videos & 69,311 across 24 tasks \\
  Training query stride & 10 frames \\
  Training duration & 100,000 steps \\
  GPUs / global batch size & 8 / 256 \\
  Microbatch size per GPU & 8 \\
  Gradient accumulation & 4 microbatches \\
  Training objective & MSE \\
  Optimizer & AdamW \\
  $(\beta_1,\beta_2)$ & $(0.9,0.95)$ \\
  $\epsilon$ & $10^{-8}$ \\
  Weight decay & $0.01$ \\
  Peak image-encoder learning rate & $10^{-5}$ \\
  Peak remaining learning rate & $10^{-4}$ \\
  Learning-rate warmup & 2,000 steps, linear \\
  Learning-rate decay & Cosine, 300k-step schedule \\
  EMA decay & $0.999$, with warmup \\
  Gradient clipping & Global norm to $1.0$ \\
  \bottomrule
  \end{tabular}
  \caption{Hyperparameters of the RoboCasa point trajectory WAM.}
  \label{tab:wam_config}
  \end{table}

\subsubsection{Robocasa Point Trajectory WAM}
\label{subsubsec:wam_imlp}

  We train a single trajectory prediction model jointly across all
  24 RoboCasa tasks. The model conditions on the two most recent
  $128\times128$ RGB observations from each of three cameras, robot
  proprioception, current scene geometry, and the task instruction.
  A shared DINOv3 ViT-S image encoder is initialized with pretrained
  weights and fully finetuned. We project its patch features to the
  decoder width and add image-position, camera, and observation-time
  embeddings. Task instructions are represented by the final-layer
  text tokens of a frozen CLIP ViT-B/32 encoder, followed by a learned
  linear projection. Text padding tokens are masked.

  We represent the 3D point cloud using aligned XYZ and RGB from all three cameras. Each  $8\times8$ patch is flattened and projected through an MLP, producing 256 scene
  tokens per camera. This scene representation is shared across all point budgets.

  For a budget of $K$ points per camera, the decoder jointly processes
  $3K$ point tokens due to the three robot cameras. Each token encodes the point's normalized image coordinates, current 3D location relative to the end-effector, and
  camera identity. We express 3D quantities in the current robot-base
  frame, dividing initial locations by $0.25$\,m and future
  displacements by $0.05$\,m. Each of the six decoder blocks applies
  self-attention across point tokens, separate cross-attention to
  the image + proprioception, 3D point cloud, and text features, and a feedforward
  network. A linear output projection predicts all 32 future 3D displacements
  for each point. The model is equivariant to the ordering of points
  within each camera.

  We train on simulator-ground-truth trajectories from 69,311
  demonstrations: 1,198 human demonstrations and 68,113 MimicGen
  demonstrations. Tasks are sampled uniformly, followed by a uniformly
  sampled query timestep within the task. We sample each batch so half of the trajectories are moving and the other half can be static or moving. This because static trajectories make up most of the scene, but it is more challenging to accurately model trajectories with complex motion. 
  
  We minimize the mean squared error of the normalized future
  displacements, averaged over valid points, future timesteps, and
  coordinates. Each optimizer update accumulates four microbatches
  with distinct $K$ values sampled from
  $\{4,8,16,32,64,128,256,512,1024,2048\}$.
  The $K$ schedule is synchronized across GPUs. Similar to WhereMoves training we mix gradients across $K$ within a microbatch. 
  At inference, we use the EMA weights from step 100,000 and predict
  all trajectories in a single forward pass. The same frozen
  trajectory model is used for every point budget.

\section{Extended Results}
\subsection{Extended Trajectory Results}
Recall that we averaged results across all $K$ in Table \ref{tab:id-results}. We provide the expanded results for every $K$ individually below, for reproducibility. See Tables \ref{tab:id-results-k4} to \ref{tab:id-results-k256}. 

Note that for some datasets, at $K=192$ and $K=256$, we start to perform worse than baselines. While this effect is relatively minor with oracle assignment, it is amplified with learned assignment. These can be viewed through the lens of failures to detect and segment small objects, as the size of each motion group will get progressively smaller as $K$ increases. We hope that future approaches will bring insights from works that investigate such issues to improve our method. 

\begin{table*}[t]
    \centering
    \small
    \setlength{\tabcolsep}{0.75pt}
\begin{tabularx}{\textwidth}{@{}lc*{12}{>{\centering\arraybackslash}X}@{}}
      \toprule
      & & \multicolumn{3}{c}{2D} & \multicolumn{9}{c}{3D} \\
      \cmidrule(lr){3-5}\cmidrule(lr){6-14}
      & & \multicolumn{3}{c}{Im2Flow2Act}
      & \multicolumn{3}{c}{RoboCasa}
      & \multicolumn{3}{c}{SynthVerse}
      & \multicolumn{3}{c}{Syn4D} \\
      \cmidrule(lr){3-5}\cmidrule(lr){6-8}\cmidrule(lr){9-11}\cmidrule(lr){12-14}
      Method & \shortstack{Oracle\\assignment} & ADE $\downarrow$ & FDE $\downarrow$ & PWT $\uparrow$
             & ADE $\downarrow$ & FDE $\downarrow$ & PWT $\uparrow$
             & ADE $\downarrow$ & FDE $\downarrow$ & PWT $\uparrow$
             & ADE $\downarrow$ & FDE $\downarrow$ & PWT $\uparrow$ \\
      \midrule
      \rowcolor[gray]{0.9} Oracle selection & $\checkmark$ & 1.31 & 3.18 & 86.41 &
      7.97 & 14.84 & 92.55 &
      145.09 & 198.51 & 62.92 &
      58.86 & 80.52 & 62.77 \\
      \midrule
      Random & $\checkmark$ & 37.27 & 63.58 & 37.10 &
      43.43 & 80.89 & 69.74 &
      1070.41 & 1674.72 & 34.31 &
      168.06 & 246.11 & 42.10 \\
      Grid & $\checkmark$ & 41.04 & 68.88 & 34.61 &
      54.09 & 100.81 & 63.04 &
      1286.38 & 2010.78 & 33.42 &
      165.29 & 241.94 & 42.54 \\
      DINOv2 & $\checkmark$ & 39.08 & 66.41 & 36.35 &
      26.04 & 48.51 & 79.50 &
      972.47 & 1500.76 & 36.79 &
      160.60 & 235.20 & 43.13 \\
      DINOv3 & $\checkmark$ & 34.18 & 57.23 & 39.70 &
      26.17 & 48.78 & 79.53 &
      905.37 & 1399.64 & 37.59 &
      156.14 & 227.61 & 43.98 \\
\bottomrule
    \end{tabularx}
    \caption{\textbf{Representative pixel assignment and motion grouping quality at $K=4$.} }
    \label{tab:id-results-k4}
\end{table*}

\begin{table*}[t]
    \centering
    \small
    \setlength{\tabcolsep}{0.75pt}
    \begin{tabularx}{\textwidth}{@{}lc*{12}{>{\centering\arraybackslash}X}@{}}
      \toprule
      & & \multicolumn{3}{c}{2D} & \multicolumn{9}{c}{3D} \\
      \cmidrule(lr){3-5}\cmidrule(lr){6-14}
      & & \multicolumn{3}{c}{Im2Flow2Act}
      & \multicolumn{3}{c}{RoboCasa}
      & \multicolumn{3}{c}{SynthVerse}
      & \multicolumn{3}{c}{Syn4D} \\
      \cmidrule(lr){3-5}\cmidrule(lr){6-8}\cmidrule(lr){9-11}\cmidrule(lr){12-14}
      Method & \shortstack{Oracle\\assignment} & ADE $\downarrow$ & FDE $\downarrow$ & PWT $\uparrow$
             & ADE $\downarrow$ & FDE $\downarrow$ & PWT $\uparrow$
             & ADE $\downarrow$ & FDE $\downarrow$ & PWT $\uparrow$
             & ADE $\downarrow$ & FDE $\downarrow$ & PWT $\uparrow$ \\
      \midrule
      \rowcolor[gray]{0.9} Oracle selection & $\checkmark$ & 1.03 & 2.50 & 89.14 &
      6.03 & 11.23 & 94.74 &
      113.59 & 156.09 & 65.98 &
      46.44 & 63.55 & 67.09 \\
      \midrule
      Random & $\checkmark$ & 35.55 & 60.60 & 38.50 &
      36.48 & 67.91 & 73.73 &
      1004.73 & 1553.44 & 36.53 &
      161.35 & 235.40 & 43.16 \\
      Grid & $\checkmark$ & 39.83 & 66.86 & 35.96 &
      29.11 & 54.05 & 76.72 &
      1164.22 & 1843.06 & 39.35 &
      157.59 & 229.23 & 43.59 \\
      DINOv2 & $\checkmark$ & 39.16 & 65.99 & 37.23 &
      23.67 & 44.06 & 80.98 &
      739.26 & 1130.37 & 39.23 &
      150.65 & 219.85 & 44.73 \\
      DINOv3 & $\checkmark$ & 29.15 & 48.83 & 43.09 &
      24.34 & 45.42 & 80.63 &
      761.83 & 1167.59 & 39.81 &
      143.51 & 208.02 & 46.10 \\
\bottomrule
    \end{tabularx}
    \caption{\textbf{Representative pixel assignment and motion grouping quality at $K=6$.} }
    \label{tab:id-results-k6}
\end{table*}

\begin{table*}[t]
    \centering
    \small
    \setlength{\tabcolsep}{0.75pt}
    \begin{tabularx}{\textwidth}{@{}lc*{12}{>{\centering\arraybackslash}X}@{}}
      \toprule
      & & \multicolumn{3}{c}{2D} & \multicolumn{9}{c}{3D} \\
      \cmidrule(lr){3-5}\cmidrule(lr){6-14}
      & & \multicolumn{3}{c}{Im2Flow2Act}
      & \multicolumn{3}{c}{RoboCasa}
      & \multicolumn{3}{c}{SynthVerse}
      & \multicolumn{3}{c}{Syn4D} \\
      \cmidrule(lr){3-5}\cmidrule(lr){6-8}\cmidrule(lr){9-11}\cmidrule(lr){12-14}
      Method & \shortstack{Oracle\\assignment} & ADE $\downarrow$ & FDE $\downarrow$ & PWT $\uparrow$
             & ADE $\downarrow$ & FDE $\downarrow$ & PWT $\uparrow$
             & ADE $\downarrow$ & FDE $\downarrow$ & PWT $\uparrow$
             & ADE $\downarrow$ & FDE $\downarrow$ & PWT $\uparrow$ \\
      \midrule
      \rowcolor[gray]{0.9} Oracle selection & $\checkmark$ & 0.88 & 2.12 & 90.71 &
      5.05 & 9.41 & 95.89 &
      95.65 & 129.82 & 68.19 &
      39.13 & 53.58 & 70.20 \\
      \midrule
      Random & $\checkmark$ & 33.44 & 57.81 & 40.08 &
      31.49 & 58.63 & 76.64 &
      878.99 & 1354.40 & 37.95 &
      155.50 & 226.27 & 44.19 \\
      Grid & $\checkmark$ & 30.76 & 54.21 & 39.90 &
      43.49 & 81.06 & 68.93 &
      869.08 & 1349.90 & 41.20 &
      151.55 & 219.48 & 44.88 \\
      DINOv2 & $\checkmark$ & 27.15 & 47.03 & 45.06 &
      21.72 & 40.42 & 82.20 &
      633.41 & 951.72 & 40.81 &
      141.34 & 204.97 & 46.46 \\
      DINOv3 & $\checkmark$ & 23.42 & 40.47 & 47.02 &
      22.71 & 42.33 & 81.65 &
      608.59 & 934.92 & 40.88 &
      133.85 & 192.52 & 47.87 \\
\bottomrule
    \end{tabularx}
    \caption{\textbf{Representative pixel assignment and motion grouping quality at $K=8$.} }
    \label{tab:id-results-k8}
\end{table*}

\begin{table*}[t]
    \centering
    \small
    \setlength{\tabcolsep}{0.75pt}
    \begin{tabularx}{\textwidth}{@{}lc*{12}{>{\centering\arraybackslash}X}@{}}
      \toprule
      & & \multicolumn{3}{c}{2D} & \multicolumn{9}{c}{3D} \\
      \cmidrule(lr){3-5}\cmidrule(lr){6-14}
      & & \multicolumn{3}{c}{Im2Flow2Act}
      & \multicolumn{3}{c}{RoboCasa}
      & \multicolumn{3}{c}{SynthVerse}
      & \multicolumn{3}{c}{Syn4D} \\
      \cmidrule(lr){3-5}\cmidrule(lr){6-8}\cmidrule(lr){9-11}\cmidrule(lr){12-14}
      Method & \shortstack{Oracle\\assignment} & ADE $\downarrow$ & FDE $\downarrow$ & PWT $\uparrow$
             & ADE $\downarrow$ & FDE $\downarrow$ & PWT $\uparrow$
             & ADE $\downarrow$ & FDE $\downarrow$ & PWT $\uparrow$
             & ADE $\downarrow$ & FDE $\downarrow$ & PWT $\uparrow$ \\
      \midrule
      \rowcolor[gray]{0.9} Oracle selection & $\checkmark$ & 0.72 & 1.73 & 92.64 &
      4.02 & 7.48 & 97.13 &
      76.80 & 105.23 & 71.09 &
      30.74 & 42.03 & 74.36 \\
      \midrule
      Random & $\checkmark$ & 29.96 & 52.44 & 43.02 &
      24.83 & 46.21 & 80.64 &
      756.29 & 1150.45 & 40.73 &
      146.47 & 212.17 & 45.83 \\
      Grid & $\checkmark$ & 30.96 & 53.04 & 46.29 &
      18.38 & 34.20 & 84.72 &
      684.27 & 1035.18 & 43.87 &
      140.99 & 204.11 & 46.77 \\
      DINOv2 & $\checkmark$ & 18.15 & 33.13 & 52.89 &
      17.53 & 32.59 & 84.92 &
      509.88 & 748.73 & 43.27 &
      128.70 & 184.64 & 48.84 \\
      DINOv3 & $\checkmark$ & 14.20 & 26.08 & 54.53 &
      18.35 & 34.16 & 84.41 &
      490.59 & 747.43 & 43.49 &
      118.56 & 169.13 & 50.75 \\
\bottomrule
    \end{tabularx}
    \caption{\textbf{Representative pixel assignment and motion grouping quality at $K=12$.} }
    \label{tab:id-results-k12}
\end{table*}

\begin{table*}[t]
    \centering
    \small
    \setlength{\tabcolsep}{0.75pt}
    \begin{tabularx}{\textwidth}{@{}lc*{12}{>{\centering\arraybackslash}X}@{}}
      \toprule
      & & \multicolumn{3}{c}{2D} & \multicolumn{9}{c}{3D} \\
      \cmidrule(lr){3-5}\cmidrule(lr){6-14}
      & & \multicolumn{3}{c}{Im2Flow2Act}
      & \multicolumn{3}{c}{RoboCasa}
      & \multicolumn{3}{c}{SynthVerse}
      & \multicolumn{3}{c}{Syn4D} \\
      \cmidrule(lr){3-5}\cmidrule(lr){6-8}\cmidrule(lr){9-11}\cmidrule(lr){12-14}
      Method & \shortstack{Oracle\\assignment} & ADE $\downarrow$ & FDE $\downarrow$ & PWT $\uparrow$
             & ADE $\downarrow$ & FDE $\downarrow$ & PWT $\uparrow$
             & ADE $\downarrow$ & FDE $\downarrow$ & PWT $\uparrow$
             & ADE $\downarrow$ & FDE $\downarrow$ & PWT $\uparrow$ \\
      \midrule
      \rowcolor[gray]{0.9} Oracle selection & $\checkmark$ & 0.63 & 1.53 & 93.82 &
      3.45 & 6.42 & 97.79 &
      65.32 & 88.63 & 72.95 &
      25.97 & 35.51 & 77.15 \\
      \midrule
      Random & $\checkmark$ & 27.47 & 48.43 & 45.11 &
      20.77 & 38.64 & 83.20 &
      631.75 & 957.94 & 43.46 &
      138.32 & 199.70 & 47.33 \\
      Grid & $\checkmark$ & 21.61 & 38.31 & 49.47 &
      15.50 & 28.79 & 86.61 &
      570.71 & 893.58 & 45.41 &
      134.22 & 193.43 & 48.27 \\
      DINOv2 & $\checkmark$ & 11.51 & 22.71 & 59.32 &
      14.59 & 27.14 & 87.00 &
      411.53 & 589.70 & 45.96 &
      118.36 & 169.06 & 51.08 \\
      DINOv3 & $\checkmark$ & 9.57 & 19.18 & 60.02 &
      14.86 & 27.63 & 86.83 &
      409.31 & 598.02 & 46.88 &
      108.24 & 154.12 & 52.89 \\
\bottomrule
    \end{tabularx}
    \caption{\textbf{Representative pixel assignment and motion grouping quality at $K=16$.} }
    \label{tab:id-results-k16}
\end{table*}

\begin{table*}[t]
    \centering
    \small
    \setlength{\tabcolsep}{0.75pt}
    \begin{tabularx}{\textwidth}{@{}lc*{12}{>{\centering\arraybackslash}X}@{}}
      \toprule
      & & \multicolumn{3}{c}{2D} & \multicolumn{9}{c}{3D} \\
      \cmidrule(lr){3-5}\cmidrule(lr){6-14}
      & & \multicolumn{3}{c}{Im2Flow2Act}
      & \multicolumn{3}{c}{RoboCasa}
      & \multicolumn{3}{c}{SynthVerse}
      & \multicolumn{3}{c}{Syn4D} \\
      \cmidrule(lr){3-5}\cmidrule(lr){6-8}\cmidrule(lr){9-11}\cmidrule(lr){12-14}
      Method & \shortstack{Oracle\\assignment} & ADE $\downarrow$ & FDE $\downarrow$ & PWT $\uparrow$
             & ADE $\downarrow$ & FDE $\downarrow$ & PWT $\uparrow$
             & ADE $\downarrow$ & FDE $\downarrow$ & PWT $\uparrow$
             & ADE $\downarrow$ & FDE $\downarrow$ & PWT $\uparrow$ \\
      \midrule
      \rowcolor[gray]{0.9} Oracle selection & $\checkmark$ & 0.52 & 1.27 & 95.25 &
      2.80 & 5.22 & 98.52 &
      53.23 & 72.94 & 75.49 &
      20.60 & 28.05 & 80.80 \\
      \midrule
      Random & $\checkmark$ & 22.28 & 40.81 & 49.37 &
      15.92 & 29.60 & 86.46 &
      474.27 & 714.02 & 46.88 &
      125.73 & 180.41 & 49.87 \\
      Grid & $\checkmark$ & 18.87 & 32.16 & 55.33 &
      11.93 & 22.15 & 89.23 &
      610.85 & 954.35 & 49.64 &
      117.88 & 167.91 & 51.54 \\
      DINOv2 & $\checkmark$ & 7.68 & 16.18 & 64.48 &
      11.21 & 20.83 & 89.69 &
      305.87 & 442.62 & 49.92 &
      103.82 & 146.65 & 54.38 \\
      DINOv3 & $\checkmark$ & 7.41 & 14.74 & 64.62 &
      10.98 & 20.40 & 89.86 &
      280.32 & 411.20 & 50.40 &
      94.18 & 131.98 & 56.18 \\
\bottomrule
    \end{tabularx}
    \caption{\textbf{Representative pixel assignment and motion grouping quality at $K=24$.} }
    \label{tab:id-results-k24}
\end{table*}

\begin{table*}[t]
    \centering
    \small
    \setlength{\tabcolsep}{0.75pt}
    \begin{tabularx}{\textwidth}{@{}lc*{12}{>{\centering\arraybackslash}X}@{}}
      \toprule
      & & \multicolumn{3}{c}{2D} & \multicolumn{9}{c}{3D} \\
      \cmidrule(lr){3-5}\cmidrule(lr){6-14}
      & & \multicolumn{3}{c}{Im2Flow2Act}
      & \multicolumn{3}{c}{RoboCasa}
      & \multicolumn{3}{c}{SynthVerse}
      & \multicolumn{3}{c}{Syn4D} \\
      \cmidrule(lr){3-5}\cmidrule(lr){6-8}\cmidrule(lr){9-11}\cmidrule(lr){12-14}
      Method & \shortstack{Oracle\\assignment} & ADE $\downarrow$ & FDE $\downarrow$ & PWT $\uparrow$
             & ADE $\downarrow$ & FDE $\downarrow$ & PWT $\uparrow$
             & ADE $\downarrow$ & FDE $\downarrow$ & PWT $\uparrow$
             & ADE $\downarrow$ & FDE $\downarrow$ & PWT $\uparrow$ \\
      \midrule
      \rowcolor[gray]{0.9} Oracle selection & $\checkmark$ & 0.46 & 1.12 & 96.11 &
      2.43 & 4.52 & 98.90 &
      45.97 & 62.79 & 77.10 &
      17.56 & 23.86 & 83.16 \\
      \midrule
      Random & $\checkmark$ & 17.96 & 33.88 & 53.33 &
      13.23 & 24.58 & 88.44 &
      411.81 & 609.20 & 49.44 &
      115.58 & 164.77 & 51.98 \\
      Grid & $\checkmark$ & 16.93 & 31.04 & 55.39 &
      10.30 & 19.10 & 90.58 &
      313.13 & 444.36 & 51.86 &
      105.06 & 149.09 & 54.25 \\
      DINOv2 & $\checkmark$ & 6.25 & 12.58 & 68.27 &
      9.36 & 17.38 & 91.35 &
      236.86 & 334.37 & 53.77 &
      93.57 & 131.89 & 56.75 \\
      DINOv3 & $\checkmark$ & 4.89 & 10.87 & 68.27 &
      9.03 & 16.76 & 91.61 &
      251.60 & 361.25 & 54.29 &
      84.39 & 117.25 & 58.78 \\
\bottomrule
    \end{tabularx}
    \caption{\textbf{Representative pixel assignment and motion grouping quality at $K=32$.} }
    \label{tab:id-results-k32}
\end{table*}

\begin{table*}[t]
    \centering
    \small
    \setlength{\tabcolsep}{0.75pt}
    \begin{tabularx}{\textwidth}{@{}lc*{12}{>{\centering\arraybackslash}X}@{}}
      \toprule
      & & \multicolumn{3}{c}{2D} & \multicolumn{9}{c}{3D} \\
      \cmidrule(lr){3-5}\cmidrule(lr){6-14}
      & & \multicolumn{3}{c}{Im2Flow2Act}
      & \multicolumn{3}{c}{RoboCasa}
      & \multicolumn{3}{c}{SynthVerse}
      & \multicolumn{3}{c}{Syn4D} \\
      \cmidrule(lr){3-5}\cmidrule(lr){6-8}\cmidrule(lr){9-11}\cmidrule(lr){12-14}
      Method & \shortstack{Oracle\\assignment} & ADE $\downarrow$ & FDE $\downarrow$ & PWT $\uparrow$
             & ADE $\downarrow$ & FDE $\downarrow$ & PWT $\uparrow$
             & ADE $\downarrow$ & FDE $\downarrow$ & PWT $\uparrow$
             & ADE $\downarrow$ & FDE $\downarrow$ & PWT $\uparrow$ \\
      \midrule
      \rowcolor[gray]{0.9} Oracle selection & $\checkmark$ & 0.38 & 0.93 & 97.13 &
      1.99 & 3.72 & 99.29 &
      37.41 & 51.12 & 79.25 &
      16.29 & 22.01 & 85.23 \\
      \midrule
      Random & $\checkmark$ & 13.67 & 26.52 & 58.90 &
      10.12 & 18.80 & 90.95 &
      321.30 & 473.71 & 52.94 &
      101.37 & 143.71 & 55.21 \\
      Grid & $\checkmark$ & 18.61 & 31.72 & 58.36 &
      7.36 & 13.67 & 93.39 &
      332.56 & 510.19 & 54.84 &
      92.98 & 131.36 & 57.34 \\
      DINOv2 & $\checkmark$ & 3.91 & 8.67 & 72.49 &
      7.37 & 13.67 & 93.31 &
      185.00 & 255.40 & 58.12 &
      80.33 & 110.90 & 60.20 \\
      DINOv3 & $\checkmark$ & 3.81 & 8.31 & 72.24 &
      7.12 & 13.21 & 93.52 &
      177.17 & 239.96 & 58.90 &
      71.60 & 98.03 & 62.22 \\
\bottomrule
    \end{tabularx}
    \caption{\textbf{Representative pixel assignment and motion grouping quality at $K=48$.} }
    \label{tab:id-results-k48}
\end{table*}

\begin{table*}[t]
    \centering
    \small
    \setlength{\tabcolsep}{0.75pt}
    \begin{tabularx}{\textwidth}{@{}lc*{12}{>{\centering\arraybackslash}X}@{}}
      \toprule
      & & \multicolumn{3}{c}{2D} & \multicolumn{9}{c}{3D} \\
      \cmidrule(lr){3-5}\cmidrule(lr){6-14}
      & & \multicolumn{3}{c}{Im2Flow2Act}
      & \multicolumn{3}{c}{RoboCasa}
      & \multicolumn{3}{c}{SynthVerse}
      & \multicolumn{3}{c}{Syn4D} \\
      \cmidrule(lr){3-5}\cmidrule(lr){6-8}\cmidrule(lr){9-11}\cmidrule(lr){12-14}
      Method & \shortstack{Oracle\\assignment} & ADE $\downarrow$ & FDE $\downarrow$ & PWT $\uparrow$
             & ADE $\downarrow$ & FDE $\downarrow$ & PWT $\uparrow$
             & ADE $\downarrow$ & FDE $\downarrow$ & PWT $\uparrow$
             & ADE $\downarrow$ & FDE $\downarrow$ & PWT $\uparrow$ \\
      \midrule
      \rowcolor[gray]{0.9} Oracle selection & $\checkmark$ & 0.34 & 0.82 & 97.73 &
      1.74 & 3.25 & 99.48 &
      33.04 & 45.13 & 80.53 &
      14.07 & 18.96 & 87.07 \\
      \midrule
      Random & $\checkmark$ & 10.21 & 20.94 & 62.95 &
      8.39 & 15.59 & 92.49 &
      251.44 & 360.36 & 55.87 &
      91.33 & 128.19 & 57.70 \\
      Grid & $\checkmark$ & 10.68 & 19.10 & 65.92 &
      6.10 & 11.33 & 94.70 &
      209.56 & 286.74 & 59.23 &
      85.54 & 120.41 & 59.26 \\
      DINOv2 & $\checkmark$ & 3.56 & 7.87 & 74.34 &
      6.22 & 11.54 & 94.52 &
      155.03 & 208.78 & 61.11 &
      71.01 & 97.39 & 62.74 \\
      DINOv3 & $\checkmark$ & 3.14 & 6.96 & 74.38 &
      6.09 & 11.29 & 94.63 &
      151.08 & 205.49 & 61.29 &
      63.18 & 85.35 & 64.77 \\
\bottomrule
    \end{tabularx}
    \caption{\textbf{Representative pixel assignment and motion grouping quality at $K=64$.} }
    \label{tab:id-results-k64}
\end{table*}

\begin{table*}[t]
    \centering
    \small
    \setlength{\tabcolsep}{0.75pt}
    \begin{tabularx}{\textwidth}{@{}lc*{12}{>{\centering\arraybackslash}X}@{}}
      \toprule
      & & \multicolumn{3}{c}{2D} & \multicolumn{9}{c}{3D} \\
      \cmidrule(lr){3-5}\cmidrule(lr){6-14}
      & & \multicolumn{3}{c}{Im2Flow2Act}
      & \multicolumn{3}{c}{RoboCasa}
      & \multicolumn{3}{c}{SynthVerse}
      & \multicolumn{3}{c}{Syn4D} \\
      \cmidrule(lr){3-5}\cmidrule(lr){6-8}\cmidrule(lr){9-11}\cmidrule(lr){12-14}
      Method & \shortstack{Oracle\\assignment} & ADE $\downarrow$ & FDE $\downarrow$ & PWT $\uparrow$
             & ADE $\downarrow$ & FDE $\downarrow$ & PWT $\uparrow$
             & ADE $\downarrow$ & FDE $\downarrow$ & PWT $\uparrow$
             & ADE $\downarrow$ & FDE $\downarrow$ & PWT $\uparrow$ \\
      \midrule
      \rowcolor[gray]{0.9} Oracle selection & $\checkmark$ & 0.29 & 0.70 & 98.38 &
      1.45 & 2.70 & 99.68 &
      27.38 & 37.53 & 82.45 &
      11.50 & 15.48 & 89.36 \\
      \midrule
      Random & $\checkmark$ & 6.49 & 13.71 & 69.37 &
      6.47 & 12.01 & 94.37 &
      181.95 & 251.09 & 60.65 &
      76.81 & 106.78 & 61.55 \\
      Grid & $\checkmark$ & 9.66 & 17.77 & 68.98 &
      4.84 & 8.98 & 96.10 &
      166.78 & 230.04 & 62.76 &
      67.44 & 93.34 & 64.21 \\
      DINOv2 & $\checkmark$ & 2.74 & 6.12 & 77.33 &
      4.94 & 9.17 & 95.96 &
      125.41 & 167.84 & 64.09 &
      59.57 & 80.79 & 66.29 \\
      DINOv3 & $\checkmark$ & 2.56 & 5.68 & 77.77 &
      4.92 & 9.12 & 95.95 &
      114.38 & 153.39 & 65.12 &
      53.05 & 71.36 & 68.19 \\
\bottomrule
    \end{tabularx}
    \caption{\textbf{Representative pixel assignment and motion grouping quality at $K=96$.} }
    \label{tab:id-results-k96}
\end{table*}

\begin{table*}[t]
    \centering
    \small
    \setlength{\tabcolsep}{0.75pt}
    \begin{tabularx}{\textwidth}{@{}lc*{12}{>{\centering\arraybackslash}X}@{}}
      \toprule
      & & \multicolumn{3}{c}{2D} & \multicolumn{9}{c}{3D} \\
      \cmidrule(lr){3-5}\cmidrule(lr){6-14}
      & & \multicolumn{3}{c}{Im2Flow2Act}
      & \multicolumn{3}{c}{RoboCasa}
      & \multicolumn{3}{c}{SynthVerse}
      & \multicolumn{3}{c}{Syn4D} \\
      \cmidrule(lr){3-5}\cmidrule(lr){6-8}\cmidrule(lr){9-11}\cmidrule(lr){12-14}
      Method & \shortstack{Oracle\\assignment} & ADE $\downarrow$ & FDE $\downarrow$ & PWT $\uparrow$
             & ADE $\downarrow$ & FDE $\downarrow$ & PWT $\uparrow$
             & ADE $\downarrow$ & FDE $\downarrow$ & PWT $\uparrow$
             & ADE $\downarrow$ & FDE $\downarrow$ & PWT $\uparrow$ \\
      \midrule
      \rowcolor[gray]{0.9} Oracle selection & $\checkmark$ & 0.26 & 0.62 & 98.76 &
      1.28 & 2.38 & 99.77 &
      24.12 & 32.99 & 83.64 &
      10.00 & 13.44 & 90.79 \\
      \midrule
      Random & $\checkmark$ & 4.54 & 10.04 & 73.03 &
      5.40 & 10.03 & 95.49 &
      155.05 & 210.43 & 62.54 &
      67.68 & 93.22 & 64.26 \\
      Grid & $\checkmark$ & 2.38 & 5.30 & 77.67 &
      4.44 & 8.24 & 96.54 &
      125.11 & 170.15 & 64.77 &
      57.95 & 79.68 & 67.41 \\
      DINOv2 & $\checkmark$ & 2.43 & 5.50 & 79.04 &
      4.21 & 7.81 & 96.80 &
      105.15 & 144.50 & 65.86 &
      52.67 & 71.00 & 68.70 \\
      DINOv3 & $\checkmark$ & 2.23 & 4.95 & 79.67 &
      4.24 & 7.87 & 96.74 &
      96.21 & 129.20 & 66.95 &
      46.66 & 62.18 & 70.55 \\
\bottomrule
    \end{tabularx}
    \caption{\textbf{Representative pixel assignment and motion grouping quality at $K=128$.} }
    \label{tab:id-results-k128}
\end{table*}

\begin{table*}[t]
    \centering
    \small
    \setlength{\tabcolsep}{0.75pt}
    \begin{tabularx}{\textwidth}{@{}lc*{12}{>{\centering\arraybackslash}X}@{}}
      \toprule
      & & \multicolumn{3}{c}{2D} & \multicolumn{9}{c}{3D} \\
      \cmidrule(lr){3-5}\cmidrule(lr){6-14}
      & & \multicolumn{3}{c}{Im2Flow2Act}
      & \multicolumn{3}{c}{RoboCasa}
      & \multicolumn{3}{c}{SynthVerse}
      & \multicolumn{3}{c}{Syn4D} \\
      \cmidrule(lr){3-5}\cmidrule(lr){6-8}\cmidrule(lr){9-11}\cmidrule(lr){12-14}
      Method & \shortstack{Oracle\\assignment} & ADE $\downarrow$ & FDE $\downarrow$ & PWT $\uparrow$
             & ADE $\downarrow$ & FDE $\downarrow$ & PWT $\uparrow$
             & ADE $\downarrow$ & FDE $\downarrow$ & PWT $\uparrow$
             & ADE $\downarrow$ & FDE $\downarrow$ & PWT $\uparrow$ \\
      \midrule
      \rowcolor[gray]{0.9} Oracle selection & $\checkmark$ & 0.23 & 0.54 & 99.16 &
      1.08 & 2.01 & 99.86 &
      20.77 & 28.60 & 84.96 &
      8.26 & 11.09 & 92.55 \\
      \midrule
      Random & $\checkmark$ & 2.84 & 6.47 & 78.30 &
      4.21 & 7.83 & 96.78 &
      117.68 & 158.77 & 64.83 &
      55.44 & 75.61 & 68.30 \\
      Grid & $\checkmark$ & 1.78 & 4.19 & 82.52 &
      3.27 & 6.07 & 97.92 &
      113.12 & 152.12 & 66.56 &
      47.61 & 64.77 & 71.00 \\
      DINOv2 & $\checkmark$ & 1.91 & 4.35 & 82.41 &
      3.38 & 6.28 & 97.75 &
      83.70 & 112.61 & 67.84 &
      43.47 & 58.16 & 72.13 \\
      DINOv3 & $\checkmark$ & 1.72 & 3.95 & 83.45 &
      3.44 & 6.39 & 97.68 &
      77.64 & 106.89 & \textbf{69.10} &
      39.06 & 52.17 & 73.70 \\
\bottomrule
    \end{tabularx}
    \caption{\textbf{Representative pixel assignment and motion grouping quality at $K=192$.} }
    \label{tab:id-results-k192}
\end{table*}

\begin{table*}[t]
    \centering
    \small
    \setlength{\tabcolsep}{0.75pt}
    \begin{tabularx}{\textwidth}{@{}lc*{12}{>{\centering\arraybackslash}X}@{}}
      \toprule
      & & \multicolumn{3}{c}{2D} & \multicolumn{9}{c}{3D} \\
      \cmidrule(lr){3-5}\cmidrule(lr){6-14}
      & & \multicolumn{3}{c}{Im2Flow2Act}
      & \multicolumn{3}{c}{RoboCasa}
      & \multicolumn{3}{c}{SynthVerse}
      & \multicolumn{3}{c}{Syn4D} \\
      \cmidrule(lr){3-5}\cmidrule(lr){6-8}\cmidrule(lr){9-11}\cmidrule(lr){12-14}
      Method & \shortstack{Oracle\\assignment} & ADE $\downarrow$ & FDE $\downarrow$ & PWT $\uparrow$
             & ADE $\downarrow$ & FDE $\downarrow$ & PWT $\uparrow$
             & ADE $\downarrow$ & FDE $\downarrow$ & PWT $\uparrow$
             & ADE $\downarrow$ & FDE $\downarrow$ & PWT $\uparrow$ \\
      \midrule
      \rowcolor[gray]{0.9} Oracle selection & $\checkmark$ & 0.20 & 0.49 & 99.37 &
      0.96 & 1.79 & 99.90 &
      18.77 & 25.85 & 85.93 &
      7.26 & 9.74 & 93.62 \\
      \midrule
      Random & $\checkmark$ & 2.07 & 4.83 & 81.59 &
      3.56 & 6.62 & 97.51 &
      98.24 & 132.42 & 66.29 &
      48.14 & 65.11 & 71.02 \\
      Grid & $\checkmark$ & 1.46 & 3.45 & 84.96 &
      2.78 & 5.17 & 98.46 &
      85.11 & 114.53 & 68.51 &
      42.41 & 57.81 & 73.13 \\
      DINOv2 & $\checkmark$ & 1.54 & 3.56 & 84.80 &
      2.90 & 5.40 & 98.29 &
      72.51 & 97.06 & 68.99 &
      38.18 & 50.77 & 74.47 \\
      DINOv3 & $\checkmark$ & 1.51 & 3.44 & 85.26 &
      2.96 & 5.50 & 98.22 &
      \textbf{64.30} & \textbf{86.35} & \textbf{70.42} &
      34.32 & 45.57 & 75.91 \\
\bottomrule
    \end{tabularx}
    \caption{\textbf{Representative pixel assignment and motion grouping quality at $K=256$.} }
    \label{tab:id-results-k256}

\end{table*}

\subsection{Extended Robotics Results}
We report specific accuracy and efficiency results for every $K$, as visualized in Fig. \ref{fig:robot-pareto}. We also provide a breakdown of success rate per task at each $K$. 
See Tables \ref{tab:robocasa-cost-accuracy-per-k} and \ref{tab:robocasa-task-success-per-k} respectively. 

Surprisingly, our selector performs better at $K=64$ and $K=128$ than at $K=256$. We believe there may be two possible reasons. First, as described earlier, our learned selection can degrade as $K$ increases due to challenges in localizing many pixels. Thus, increased performance when our selection is better may indicate that learning to improve selection may give improvements in downstream performance as well.  Second, because there are more distinct motions at $K=256$ rather than $K=64$, there is a larger chance for residual error when generating trajectories to build up and negatively impact performance. 

\begin{table}[t]
    \centering
    \small
    \setlength{\tabcolsep}{1pt}
    \begin{tabularx}{\columnwidth}{@{}l*{5}{>{\centering\arraybackslash}X}@{}}
        \toprule
        & \multicolumn{2}{c}{GFLOPs} & \multicolumn{2}{c}{Time (ms)} & \\
        \cmidrule(lr){2-3}\cmidrule(lr){4-5}
        $K$ & Gen. & Sel. & Gen. & Sel. & Succ. \\
        \midrule
          4 &  19.3 & 10.1 &  4.0 & 2.7 & 51.6\% \\
          8 &  21.1 & 10.7 &  4.3 & 2.7 & 54.3\% \\
         16 &  24.8 & 11.8 &  4.7 & 2.8 & 55.0\% \\
         32 &  32.2 & 14.0 &  5.1 & 2.8 & 55.6\% \\
         64 &  47.2 & 18.5 &  6.4 & 3.1 & 57.1\% \\
        128 &  78.4 & 27.8 &  8.3 & 3.3 & \textbf{58.0\%} \\
        256 & 144.8 & 47.8 & 13.5 & 3.9 & 56.7\% \\
        \bottomrule
    \end{tabularx}

    \caption{\textbf{Robocasa efficiency and success rates at every $K$. }}
    \label{tab:robocasa-cost-accuracy-per-k}
\end{table}

\begin{table}[t]
    \centering
    \small
    \setlength{\tabcolsep}{1pt}
    \begin{tabularx}{\columnwidth}{@{}l*{7}{>{\centering\arraybackslash}X}@{}}
        \toprule
        & \multicolumn{7}{c}{Number of trajectories ($K$)} \\
        \cmidrule(lr){2-8}
        Task & 4 & 8 & 16 & 32 & 64 & 128 & 256 \\
        \midrule
        PnPCounterToCab       & 30 & \textbf{44} & 26 & 24 & 24 & 28 & 36 \\
        PnPCabToCounter       & \textbf{28} & 26 & 20 & 24 & 18 & 14 & 6 \\
        PnPCounterToSink      & \textbf{64} & 42 & 50 & 52 & 56 & 58 & \textbf{64} \\
        PnPSinkToCounter      & \textbf{60} & 38 & 22 & 12 & 24 & 22 & 34 \\
        PnPCounterToMicrowave & 12 & 16 & 18 & \textbf{22} & 20 & 20 & 16 \\
        PnPMicrowaveToCounter & \textbf{46} & \textbf{46} & 44 & 30 & 34 & 38 & 34 \\
        PnPCounterToStove     & \textbf{36} & 32 & 34 & 32 & 26 & 28 & 30 \\
        PnPStoveToCounter     & \textbf{62} & 56 & 48 & 54 & 48 & 54 & 54 \\
        OpenSingleDoor        & \textbf{86} & 84 & 78 & 80 & 84 & \textbf{86} & 78 \\
        CloseSingleDoor       & 96 & 98 & \textbf{100} & 96 & 98 & 98 & \textbf{100} \\
        OpenDoubleDoor        & 32 & 72 & 82 & 82 & 72 & 72 & \textbf{90} \\
        CloseDoubleDoor       & 90 & 90 & 90 & 88 & 86 & \textbf{94} & 88 \\
        OpenDrawer            & 68 & 72 & \textbf{76} & 74 & 60 & 68 & 74 \\
        CloseDrawer           & 86 & 96 & \textbf{100} & 96 & 96 & 96 & 98 \\
        TurnOnSinkFaucet      & 22 & 44 & 56 & 52 & \textbf{64} & 56 & 58 \\
        TurnOffSinkFaucet     & 46 & 40 & 54 & 58 & 62 & \textbf{68} & 60 \\
        TurnSinkSpout         & 92 & 94 & 94 & 92 & 96 & 92 & \textbf{98} \\
        TurnOnStove           & 46 & 52 & 52 & 62 & \textbf{66} & 62 & 56 \\
        TurnOffStove          & 14 & 18 & 20 & \textbf{38} & 22 & 18 & 16 \\
        CoffeeSetupMug        & 16 & 22 & 14 & 10 & 24 & \textbf{36} & 26 \\
        CoffeeServeMug        & 12 & 30 & 48 & 48 & 54 & \textbf{60} & 40 \\
        CoffeePressButton     & 74 & 66 & 62 & 70 & 88 & \textbf{92} & 90 \\
        TurnOnMicrowave       & 68 & 72 & 80 & 86 & \textbf{88} & 78 & 70 \\
        TurnOffMicrowave      & 52 & 54 & 52 & 52 & \textbf{60} & 54 & 44 \\
        \bottomrule
    \end{tabularx}

    \caption{\textbf{RoboCasa success rate (\%) by task and trajectory count.}}
    \label{tab:robocasa-task-success-per-k}
    \vspace{-0.5cm}
\end{table}

\end{document}